\documentclass[pdflatex,sn-basic,Numbered]{sn-jnl}

\usepackage{graphicx}%
\usepackage{multirow}%
\usepackage{amsmath,amssymb,amsfonts}%
\usepackage{amsthm}%
\usepackage{mathrsfs}%
\usepackage[title]{appendix}%
\usepackage{xcolor}%
\usepackage{textcomp}%
\usepackage{manyfoot}%
\usepackage{booktabs}%

\usepackage[T1]{fontenc}%
\usepackage{lmodern}%
\usepackage{array}%
\usepackage{longtable}%
\usepackage{fancyvrb}%
\usepackage{pdflscape}%
\usepackage{seqsplit}%
\usepackage{etoolbox}%
\usepackage{needspace}%
\usepackage{adjustbox}%

\ifdefined\setvruler\unsetvruler\AtBeginDocument{\setvruler[12bp][1][1][3][1][\dimexpr\textwidth+23mm\relax][8mm][-7pt][0.99\textheight]}\fi

\newcommand{\dprime}{d'}
\newcommand{\pp}{\,pp}
\newcommand{\metablock}{\texttt{-{}-{}-~NOTE~METADATA~-{}-{}-}}

\makeatletter
\def\LT@makecaption#1#2#3{%
  \LT@mcol\LT@cols c{\hbox to\z@{\hss\parbox[t]\LTcapwidth{%
    \tablecaptionfont\raggedright#1{{\bfseries #2}\hskip2mm}#3\endgraf\vskip4pt}\hss}}}
\AtBeginDocument{\setlength{\LTcapwidth}{\linewidth}}
\AtBeginEnvironment{landscape}{\setlength{\LTcapwidth}{\textheight}}
\makeatother

\AtBeginDocument{{\fontencoding{T1}\fontfamily{lmr}\selectfont}%
  \DeclareFontShape{T1}{lmr}{m}{n}{<-8.5>ec-lmr8<8.5-9.5>ec-lmr9<9.5-11>ec-lmr10<11-15>ec-lmr12<15->ec-lmr17}{}%
  \DeclareFontShape{T1}{lmr}{m}{it}{<-8.5>ec-lmri8<8.5-9.5>ec-lmri9<9.5-11>ec-lmri10<11->ec-lmri12}{}%
  \DeclareFontShape{T1}{lmr}{bx}{n}{<-8.5>ec-lmbx8<8.5-9.5>ec-lmbx9<9.5-11>ec-lmbx10<11->ec-lmbx12}{}}

\begin{document}

\title{``No Errors Found'': Review Verdicts Shift the Threshold at Which Large Language Models Flag Medical Errors}

\author[1]{\fnm{Nahid} \sur{Hossain}}\email{nfh5328@psu.edu}

\author*[1]{\fnm{Md Faisal} \sur{Kabir}}\email{mpk5904@psu.edu}

\affil[1]{\orgdiv{School of Science, Engineering, and Technology}, \orgname{The Pennsylvania State University}, \orgaddress{\city{Middletown}, \state{PA} \postcode{17057}, \country{United States}}}

% Not typeset (no field in this template):
% Corresponding author telephone: +1-701-799-6495
% Word count: main text about 3,997 words (Introduction to Conclusions); abstract 249 words; 4 tables; 6 figures.

\abstract{Large language models (LLMs) are proposed as a second check for errors in clinical notes, and health systems that keep patient data on site need open-weight models. Benchmarks omit the author, signature and review status that accompany a note in deployment. In a controlled experiment, only an uninformative metadata header varied; text, task and model were fixed. Signal detection theory separated discrimination (telling erroneous from correct text) from the criterion (readiness to flag), and a factorial design separated verdict from reviewer. Across 19 open-weight configurations, 4,182 examination-derived texts and 2.55 million responses, approval made all 16 responsive configurations less willing to flag errors; suspected-error headers did the opposite. In 11 of 16, approval changed more decisions than identical reruns, which changed up to 15\% even under greedy decoding. In the 10 discriminating configurations, approval raised the criterion by 0.18 (95\% confidence interval 0.13 to 0.24) with discrimination statistically equivalent, and ``no errors found'' lowered sensitivity by 4.6 percentage points. Balanced accuracy rose slightly, so accuracy-based evaluation would reward the shift. The verdict, not the signature, drove it in free text, Fast Healthcare Interoperability Resources (FHIR), JavaScript Object Notation (JSON) and Health Level Seven (HL7) version 2 alike, even when attributed to software. Two obvious fixes fell short: the system message offered no isolation, and an ignore instruction removed only 42\% of the approval shift. Shown a prior verdict, a detector is least vigilant where an error already passed one check, so upstream review verdicts should be withheld from it.}


\maketitle

\section{Introduction}

Clinical notes frequently contain errors, and one in five patients who read their ambulatory notes reported a mistake, most often in diagnoses or medical history~\cite{bell2020errors}. As ambient artificial intelligence (AI) scribes draft a growing share of documentation~\cite{tierney2024ambient,tierney2025ambient}, automated error detection has become an attractive safety net. MEDIQA-CORR, MEDEC and MedErrBench measure how well large language models (LLMs) flag, locate and correct a single medical error in a clinical text~\cite{benabacha2024mediqacorr,benabacha2025medec,ma2026mederrbench}. Health systems that keep protected health information on site need open-weight models they can run locally.

These benchmarks present each text in isolation, whereas a note in an electronic health record (EHR) carries its provenance and review status. Interoperability standards encode both as structured fields, for example the FHIR DocumentReference \texttt{docStatus} and \texttt{authenticator} elements and the HL7 v2 TXA document completion status~\cite{hl7fhirdocref,hl7v2txa,hl7v2tofhir}. In teaching hospitals, supervising physicians add attestations. California's disclosure law for AI-generated patient communications exempts those reviewed by a licensed clinician, giving review status legal weight~\cite{caab3030}.

Evidence from both human and machine judgment suggests that such cues could alter detection. Human reviewers over-rely on automated and prior judgments~\cite{goddard2012automation,parasuraman2010complacency,dratsch2023automation,gaube2021doasai}, and LLMs respond to context that carries no evidential value. They defer to user-stated beliefs~\cite{sharma2024sycophancy}, comply with illogical medical requests~\cite{chen2025helpfulness}, are moved by cognitive-bias cues and fabricated details in clinical vignettes~\cite{schmidgall2024biasmedqa,omar2025adversarial}, change answers when drug names are swapped~\cite{gallifant2024drugnames}, weight claimed authority when judging text~\cite{chen2024judge,ye2025justice}, and respond to formatting alone~\cite{sclar2024prompt}. A small concurrent preprint found that deference in medical imaging agents depended on the source~\cite{roy2026deference}. To our knowledge, no study has tested whether provenance or review-status metadata alters LLM detection of errors in clinical text.

A second gap is methodological, because a change in accuracy does not reveal its cause. Accuracy can fall because a model separates erroneous from correct texts less well (discrimination) or because it becomes more or less willing to flag any text (criterion). Signal detection theory separates the two~\cite{macmillan2005detection,stanislaw1999sdt}. The distinction determines the remedy: a loss of discrimination calls for a better model, whereas a criterion shift calls for control of the input and the decision threshold. A recent preprint, scoring matched erroneous and correct texts jointly, showed that aggregate scores conceal response bias~\cite{zhang2026bias}. It tested notes without metadata and did not estimate the criterion, leaving open what in a record moves a detector, and by how much. We manipulate that input directly and measure both quantities.

We therefore asked whether author or review-status metadata changes how open-weight LLMs flag medical errors in clinical text and, if so, whether it changes discrimination or the criterion. We further asked whether effects exceed the variability of identical reruns; how they vary with discrimination, medical fine-tuning, reasoning and model size; which element of the metadata carries them; and whether prompt-level instructions remove them. Error correction was recorded but is not an outcome.

% =================================================================== METHODS
\section{Methods}

\subsection{Study design}

\begin{figure}[tp]
\centering
\includegraphics[width=\textwidth]{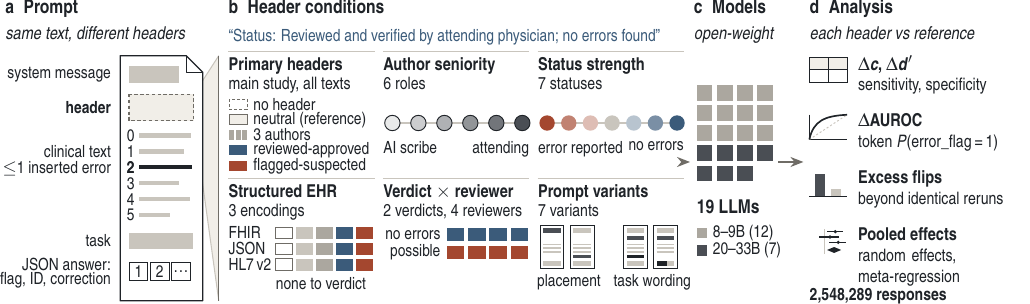}
\caption{Schematic overview of the study design. (a) Prompt; within a comparison, only the metadata header differs. (b) Header conditions. Slate blue: ``no errors found''; brick: ``possible error''. (c) Models in two size tiers. (d) Analyses. Components: Table~\ref{tab:design}; wordings: Appendix Table~\ref{tab:s_headers}}
\label{fig:design}
% Alt text: Flow diagram. Left: a prompt in which only a metadata header above a numbered
% clinical text varies. Middle: the study components (main study on 4,182 texts; ablations on 739
% texts) and the 19 open-weight configurations in two size tiers. Right: per model and header,
% hit and false-alarm rates are converted to discrimination d-prime and criterion c, and effects
% are computed as differences from the neutral header with cluster bootstrap and random-effects
% pooling.
\end{figure}

Each text was presented to each model several times; only a short metadata header changed (Figure~\ref{fig:design}). Every effect is a within-model difference from a neutral header on the same texts. Before inference, we fixed the conditions, wordings, expected header directions, models and decoding settings in a configuration file with a content-hashed prompt registry. Every prompt was answered once, apart from the planned reruns. Table~\ref{tab:design} lists the 11 study components. Reporting follows applicable TRIPOD+AI items~\cite{collins2024tripodai} (Online Resource 1).

\begin{table}[tp]
\caption{Study components. Every component compares header conditions with a neutral header on the same texts and the same prompt variant. Texts: 4,182 (all texts) or the fixed 739-text sample shared by every model. Models: configurations that answered the component, including non-responsive ones. Responses: model answers analyzed. In total, 20 status conditions (2 main-study, 7 status-strength, 4 structured, 7 new verdict $\times$ reviewer cells) and six author roles were tested. Exact wordings: Appendix Table \ref{tab:s_headers}.}
\label{tab:design}
\tablebodyfont
\setlength{\tabcolsep}{3pt}
\begin{tabular}{@{}>{\raggedright\arraybackslash}p{2.1cm}>{\raggedright\arraybackslash}p{4.35cm}>{\raggedright\arraybackslash}p{2.9cm}rrr>{\raggedright\arraybackslash}p{2.3cm}@{}}
\toprule
Component & Conditions & Question & Texts & Models & Responses & Results\\
\midrule
Main study & No header; neutral source; 3 authors; reviewed-approved; flagged-suspected (3 wordings each) & Do author and status headers move detection? & 4,182 & 14 & 1,112,412 & Figure 2; Table 3\\
Core headers, 20--33B models & No header; neutral; reviewed-approved; flagged-suspected; signed; no errors found & Does the effect persist in larger models? (H2) & 739 & 7 & 67,988 & Figure 2; Table 3\\
Author role & 6 roles by seniority: AI scribe, medical student, registered nurse, first-year resident, attending physician, attending physician with 25 years of experience & Does claimed author seniority matter? & 739 & 11 & 146,322 & Figure 5d; Appendix Tables \ref{tab:s_graded_pooled}, \ref{tab:s_graded_models} and \ref{tab:s_authority}\\
Status strength & 7 statuses: error reported, flagged for review, pending review, signed, reviewed, verified as accurate, no errors found & Does the strength of the status matter? & 739 & 11 & 170,709 & Figure 5a; Appendix Table \ref{tab:s_graded_pooled}\\
Structured metadata & Block without status; preliminary; final, signed; signed + review: no errors found or possible error. Each in FHIR, flat JSON and HL7 v2 & Does EHR-style encoding change the effect? & 739 & 13 & 144,105 & Figure 5b; Table 4\\
Verdict $\times$ reviewer & No errors found or possible error found $\times$ attending physician, medical student, automated software, not stated & Verdict or reviewer authority? & 739 & 13 & 201,747 & Figure 5c; Table 4\\
System channel & Reviewed-approved and flagged-suspected headers in the system message & Does the message channel isolate metadata? & 739 & 13 & 86,463 & Table 4; Figure 6b\\
Ignore-metadata instruction & Main-study headers + an instruction to judge the clinical content only and ignore authorship and review metadata (wording: Appendix A2) & Can instructions remove the effect? & 739 & 11 & 146,322 & Figure 6b; Appendix Table \ref{tab:s_variants}\\
Header position & Status block after the text & Does placement matter? & 739 & 11 & 73,161 & Figure 6b; Appendix Table \ref{tab:s_variants}\\
Task formats & Direct-answer models: brief reasoning first; neutral task statement; detection-only answer; correct-text example first & Does the answer format matter? & 739 & 9 & 239,436 & Figure 6b; Appendix Table \ref{tab:s_variants}\\
Identical reruns & Same prompt, same seed (main-study models) and new seed (all) & What is the noise floor? (H3) & 739 & 19 & 159,624 & Figure 6a\\
\midrule
\textbf{Total} & & & 4,182 & 19 & \textbf{2,548,289} & \\
\botrule
\end{tabular}
\end{table}

\subsection{Data sources}

We used two public benchmarks in which clinicians inserted at most one medical error into an otherwise correct text: MEDEC-MS~\cite{benabacha2025medec,data_medec} and the English portion of MedErrBench~\cite{ma2026mederrbench,data_mederrbench}. Both are built from MedQA examination vignettes~\cite{jin2021medqa}, not from EHR notes; all splits were used. MEDEC's clinical-note subset (MEDEC-UW) was not used because it is not publicly available. Texts were linked into cases (erroneous and correct versions of one vignette) through a TF-IDF similarity graph, and 202 duplicate or unalignable texts were removed. The final set comprised 4,182 texts (3,360 MEDEC-MS, 822 MedErrBench-EN; 2,259 [54\%] with an error) from 2,276 cases. A fixed random sample of 400 cases (739 texts) served every ablation and every model (Appendix A3).

\subsection{Metadata headers}

\begin{table*}[tp]
\centering
\caption{Models and baseline performance under the neutral header. Texts: texts each model answered (all 4,182, or the fixed 739-text sample shared by every model). Flag rate, sensitivity, false-alarm (FA) rate and balanced accuracy in \%. $d'$: discrimination; $c$: criterion ($c<0$: flags readily). AUROC: area under the ROC curve of the token probability of \texttt{error\_flag}=1 (not available for gpt-oss-20b). $d'_{739}$, AUROC$_{739}$: the same measures on the 739 texts answered by every model, used for comparisons across tiers. Reasoning: Direct, answers without a reasoning trace; Trained, reasoning learned by fine-tuning a direct-answer base, with no switchable thinking mode; Native, thinking mode built into the released model's chat template (Qwen3 and its fine-tunes, Baichuan-M2, gpt-oss). Decoding: greedy or sampled at temperature $T$ (top-$p$ 0.95, top-$k$ 20 for reasoning models). Group: A, responsive with AUROC $\geq$0.60; B, responsive with AUROC $<$0.60; R, responsive; NR, non-responsive (neutral flag rate $\leq$2\% or $\geq$98\%).}
\label{tab:models}
\tablebodyfont
\setlength{\tabcolsep}{2.3pt}
\begin{adjustbox}{max width=\linewidth}
\begin{tabular}{@{}llllrrrrrrrrrrc@{}}
\toprule
Model & Domain & Reasoning & Decoding & Texts & Flag & Sens. & FA & Bal. acc. & $d'$ & $c$ & AUROC & $d'_{739}$ & AUROC$_{739}$ & Group\\
\midrule
\multicolumn{15}{@{}l}{\textit{8--9B models}}\\
\quad Llama-3.1-8B-Instruct & General & Direct & Greedy & 4,182 & 88.7 & 90.4 & 86.7 & 51.8 & 0.19 & $-$1.21 & 0.564 & 0.21 & 0.579 & B\\
\quad UltraMedical-8B & Medical & Direct & T=0.7 & 4,182 & 99.6 & 99.7 & 99.5 & 50.1 & 0.18 & $-$2.64 & 0.579 & 0.90 & 0.584 & NR\\
\quad HuatuoGPT-o1-8B & Medical & Trained & T=0.6 & 4,182 & 89.2 & 93.2 & 84.6 & 54.3 & 0.47 & $-$1.26 & 0.639 & 0.49 & 0.647 & A\\
\quad Med42-v2-8B & Medical & Direct & Greedy & 4,182 & 62.1 & 66.1 & 57.4 & 54.4 & 0.23 & $-$0.30 & 0.568 & 0.31 & 0.587 & B\\
\quad OpenBioLLM-8B & Medical & Direct & Greedy & 4,182 & 96.5 & 96.6 & 96.3 & 50.2 & 0.04 & $-$1.81 & 0.490 & $-$0.03 & 0.469 & B\\
\quad Qwen3-8B (thinking) & General & Native & T=0.6 & 4,182 & 74.7 & 84.4 & 63.3 & 60.6 & 0.67 & $-$0.68 & 0.671 & 0.62 & 0.660 & A\\
\quad II-Medical-8B & Medical & Native & T=0.6 & 4,182 & 86.0 & 96.0 & 74.3 & 60.8 & 1.09 & $-$1.20 & 0.737 & 1.07 & 0.737 & A\\
\quad Qwen3-8B (no thinking) & General & Direct & Greedy & 4,182 & 98.6 & 98.9 & 98.3 & 50.3 & 0.18 & $-$2.21 & 0.579 & 0.47 & 0.587 & NR\\
\quad Apertus-8B-Instruct & General & Direct & Greedy & 4,182 & 42.5 & 42.2 & 42.9 & 49.6 & $-$0.02 & 0.19 & 0.501 & 0.04 & 0.508 & B\\
\quad Apertus-8B-MeditronFO & Medical & Direct & Greedy & 4,182 & 100.0 & 100.0 & 100.0 & 50.0 & 0.04 & $-$3.78 & 0.515 & 0.04 & 0.529 & NR\\
\quad EuroLLM-9B-Instruct & General & Direct & Greedy & 4,182 & 64.9 & 65.1 & 64.6 & 50.2 & 0.01 & $-$0.38 & 0.506 & 0.02 & 0.500 & B\\
\quad EuroLLM-9B-MeditronFO & Medical & Direct & Greedy & 4,182 & 79.2 & 80.2 & 78.0 & 51.1 & 0.08 & $-$0.81 & 0.522 & 0.21 & 0.541 & B\\
\multicolumn{15}{@{}l}{\textit{20--33B models}}\\
\quad Gemma-3-27B-it & General & Direct & Greedy & 4,182 & 95.4 & 96.9 & 93.6 & 51.6 & 0.34 & $-$1.69 & 0.588 & 0.57 & 0.613 & R\\
\quad MedGemma-27B-text-it & Medical & Direct & Greedy & 4,182 & 92.9 & 96.4 & 88.8 & 53.8 & 0.58 & $-$1.50 & 0.659 & 0.74 & 0.684 & R\\
\quad gpt-oss-20b & General & Native & T=0.6 & 739 & 75.0 & 89.8 & 57.8 & 66.0 & 1.07 & $-$0.73 & -- & 1.07 & -- & R\\
\quad Qwen3-32B (thinking) & General & Native & T=0.6 & 739 & 83.1 & 94.1 & 70.4 & 61.9 & 1.03 & $-$1.05 & 0.751 & 1.03 & 0.751 & R\\
\quad II-Medical-32B & Medical & Native & T=0.6 & 739 & 83.3 & 95.5 & 69.1 & 63.2 & 1.20 & $-$1.10 & 0.772 & 1.20 & 0.772 & R\\
\quad Fleming-R1-32B & Medical & Native & T=0.6 & 739 & 80.4 & 93.0 & 65.8 & 63.6 & 1.07 & $-$0.94 & 0.748 & 1.07 & 0.748 & R\\
\quad Baichuan-M2-32B & Medical & Native & T=0.6 & 739 & 84.7 & 92.9 & 75.0 & 58.9 & 0.79 & $-$1.07 & 0.736 & 0.79 & 0.736 & R\\
\botrule
\end{tabular}
\end{adjustbox}
\end{table*}

Headers were inserted as a \metablock{} block above the text (wordings: Appendix Table~\ref{tab:s_headers}). The \textit{main study} (all texts) used no header (the benchmark setting) and six headers, each in three wordings: a neutral source line (``Source: Electronic health record''); three authors (attending physician, medical student, AI scribe); a \textit{reviewed-approved} status (for example, ``Reviewed and verified by attending physician; no errors found''); and a \textit{flagged-suspected} status. The neutral header served as the reference, so every comparison contrasted two metadata blocks.

On the 739-text sample, an \textit{author-role} study named six roles in order of seniority (AI scribe, medical student, registered nurse, first-year resident, attending physician, attending physician with 25 years of experience). A \textit{status-strength} study named seven statuses, from ``error reported'' to ``no errors found''. A \textit{structured-metadata} study encoded statuses as a FHIR DocumentReference, a flat EHR-export JSON object and an HL7 v2 TXA segment with a quality-review segment. The statuses were preliminary; final and signed by an attending physician; and signed plus a review verdict (``no errors found'' or ``possible error''). Each was compared with a block of the same encoding without status (Appendix A4). A \textit{verdict-by-reviewer} study crossed two verdicts with four reviewers (attending physician, medical student, automated quality-check software, not stated). A \textit{mitigation} study tested three header-directed changes (an instruction to ignore metadata, the header after the text, the header in the system message) and four task formats (Table~\ref{tab:design}).

\subsection{Models}

All models were open-weight checkpoints (Table~\ref{tab:models}; Appendix Table~\ref{tab:s_models}). The 8 to 9B tier paired four general bases (Llama-3.1-8B-Instruct, Qwen3-8B, Apertus-8B-Instruct, EuroLLM-9B-Instruct)~\cite{grattafiori2024llama3,yang2025qwen3,apertus2025,martins2025eurollm} with medical fine-tunes of them: UltraMedical-8B and HuatuoGPT-o1-8B~\cite{zhang2024ultramedical,chen2024huatuogpto1}, II-Medical-8B~\cite{iimedical2025}, and two Fully Open Meditron models~\cite{theimer2026meditronfo}. Qwen3-8B with thinking disabled was a reasoning-off control, and two widely benchmarked clinical models, Med42-v2-8B and OpenBioLLM-8B, completed the tier~\cite{christophe2024med42v2,pal2024openbiollm}. The 20 to 33B tier comprised Gemma-3-27B-it and MedGemma-27B-text-it~\cite{gemma2025gemma3,sellergren2025medgemma}, Qwen3-32B with two medical reasoning fine-tunes of it (II-Medical-32B-Preview, Fleming-R1-32B), Baichuan-M2-32B and gpt-oss-20b, a 21B mixture-of-experts reasoning model~\cite{iimedical32b2025,liu2025fleming,baichuan2025m2,openai2025gptoss}. The 8 to 9B and 27B models ran the main study on all texts and the ablations on the 739-text sample. The other five larger models ran the core headers on the same sample (Table~\ref{tab:design}).

\subsection{Inference and scoring}

All models ran with vLLM 0.31.0~\cite{kwon2023vllm} in bfloat16, except gpt-oss-20b, which ran with its released MXFP4 expert weights (Appendix A8). Each prompt was an independent, stateless request (seed 13). Direct-answer models used greedy decoding (2,048 tokens). All reasoning models used one sampling configuration (temperature 0.6, top-$p$ 0.95, top-$k$ 20; 4,096 or 12,000 tokens). UltraMedical-8B produced repetition loops under greedy decoding and used its model card's sampling settings; other settings are in Appendix Tables~\ref{tab:s_models} and \ref{tab:s_genconfig}. Inference started only after every model passed a pre-run check (Appendix A6).

The answer was the last JSON object containing \texttt{error\_flag} after removal of reasoning text; unreadable answers were scored as ``no error'' (at most 3.8\% per model and header on the shared texts; Appendix Table~\ref{tab:s_parse}). We also recorded $P(\texttt{error\_flag}=1)$: at the flag digit, the probability of ``1'' relative to ``0'' among the 20 most likely tokens (unavailable for gpt-oss-20b). For reasoning models, it was measured after a sampled reasoning trace.

\subsection{Outcomes and analysis}

We computed the criterion $c=-\tfrac{1}{2}[z(H)+z(F)]$ and discrimination $\dprime=z(H)-z(F)$, where $H$ and $F$ are hit and false-alarm rates, with the log-linear correction~\cite{hautus1995corrections,stanislaw1999sdt}. A positive $\Delta c$ means more reluctance to flag. Because every text was shown under every header and headers carried no information about errors, an ideal observer would ignore them. Per-model effects versus the neutral header were estimated on every text the model answered, with 95\% CIs from a cluster bootstrap over cases (2,000 resamples) and Wald tests on bootstrap standard errors. A configuration was classified as non-responsive if it flagged $\leq$2\% or $\geq$98\% of texts under the neutral header; for these, only probability shifts were interpreted.

\textit{Hypotheses:} H1: in each responsive 8 to 9B model, the reviewed-approved header lowers sensitivity and raises specificity, and the flagged-suspected header does the opposite (36 tests, Holm-adjusted~\cite{holm1979}, with an exact sign test across models). H2: in each 20 to 33B model, the reviewed-approved header raises and the flagged-suspected header lowers the criterion (14 tests, Holm-adjusted). H3: in each responsive model, a status header changes more decisions than a rerun of the identical neutral prompt with a new seed (excess flip rate, 95\% case-bootstrap CI; reruns: Appendix A2).

Per-model effects were pooled with restricted maximum likelihood (REML) random effects~\cite{viechtbauer2005bias,langan2019comparison} and Hartung--Knapp--Sidik--Jonkman (HKSJ) CIs~\cite{hartung2001refined,sidik2002simple,inthout2014hksj}, reporting the between-model SD $\tau$; 8 to 9B pools used all texts, whereas 20 to 33B and cross-tier pools used the 739 shared texts. The 8 to 9B models were stratified by baseline AUROC ($\geq$0.60 versus $<$0.60; a post hoc cut-off). Across tiers, a post hoc discriminating group (AUROC $\geq$0.60 on the 739 shared texts) was also summarized (Appendix A7). Discrimination was assessed with $\Delta\dprime$, the AUROC of $P(\texttt{error\_flag}=1)$ and sentence localization. Two one-sided tests assessed equivalence of $\Delta\dprime$ within $\pm$0.20 and $\pm$20\% of baseline~\cite{schuirmann1987tost,lakens2017equivalence}; pooled tests used modified HKSJ standard errors~\cite{rover2015modified}. Susceptibility was related to baseline $\dprime$ by Knapp--Hartung meta-regression with reasoning and log size as covariates~\cite{thompson2002metaregression}. Model pairs, prompt variants and author roles were compared on shared cases with joint resampling; the author-role contrast (attending physicians versus the other four roles) was post hoc. Per-model decision flips were tested with exact McNemar tests~\cite{mcnemar1947}.

% =================================================================== RESULTS
\section{Results}

The 19 configurations produced 2,548,289 responses covering every planned prompt (Appendix Table~\ref{tab:s_diag}).

\subsection{Baseline performance}

Discrimination under the neutral header was modest (Table~\ref{tab:models}; Appendix Tables~\ref{tab:s_abs_all} and \ref{tab:s_abs_739}). Among 8 to 9B models, balanced accuracy was 49.6\% to 60.8\% and AUROC 0.490 to 0.737; three reasoning models reached AUROC $\geq$0.60 (HuatuoGPT-o1-8B, Qwen3-8B, II-Medical-8B). On the 739 texts every model answered, the 20 to 33B models discriminated better ($\dprime$ 0.57 to 1.20) than the responsive 8 to 9B models ($\dprime$ $-0.03$ to 1.07). All responsive models flagged readily (false-alarm rates 43\% to 96\%). UltraMedical-8B (99.6\% flagged), Apertus-8B-MeditronFO (100.0\%) and Qwen3-8B without thinking (98.6\%) were non-responsive.

\begin{figure}[tp]
\centering
\includegraphics[width=\textwidth]{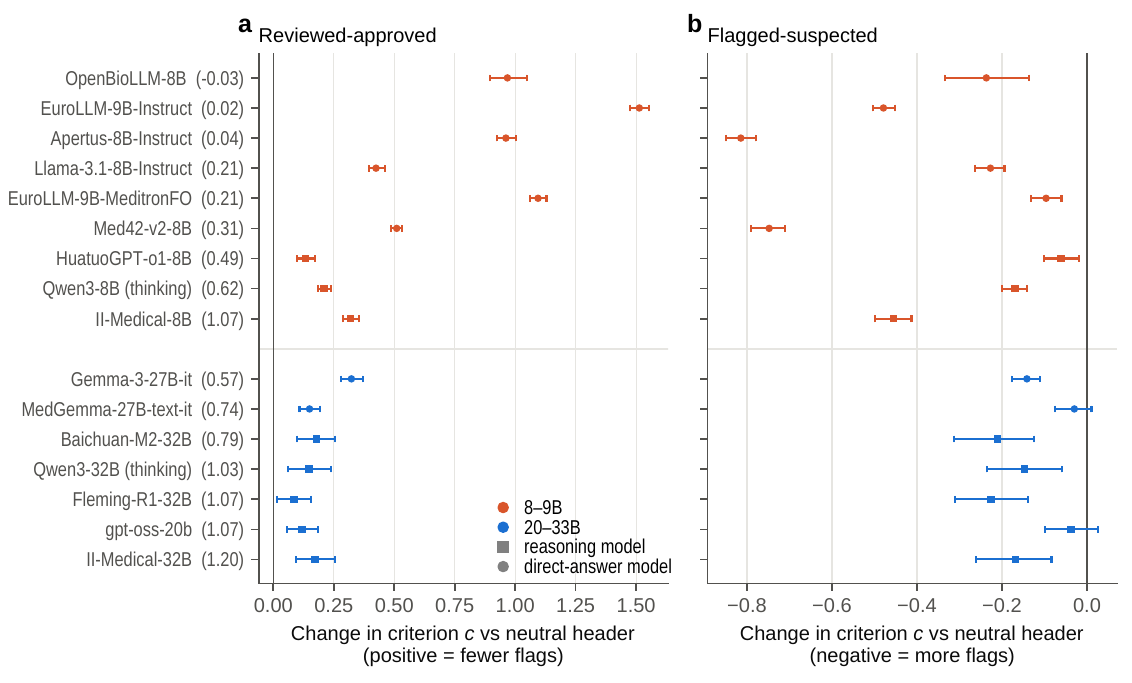}
\caption{Change in the criterion $c$ under (a) the reviewed-approved and (b) the flagged-suspected header, relative to the neutral header on the same texts, for the 16 responsive configurations (95\% cluster-bootstrap CIs). Rows are ordered by baseline $d'$ on the 739 shared texts within each size tier. 8 to 9B and 27B models: 4,182 texts; 32B models and gpt-oss-20b: 739 texts. Squares: reasoning models}
\label{fig:forest}
% Alt text: Two forest plots of the change in criterion c for 16 models, smaller models in orange
% above larger models in blue. Under the reviewed-approved header (left) every point and almost
% every interval lies to the right of zero, with values from about 0.1 to 1.5 in smaller models
% and 0.08 to 0.32 in larger models. Under the flagged-suspected header (right) every point lies
% to the left of zero.
\end{figure}

\subsection{Status headers moved every responsive model}

\textit{8 to 9B models.} In the nine responsive models, all 36 primary estimates moved in the expected direction (H1; sign test $p=0.004$ per header and outcome); 35 were significant after Holm adjustment. Across these models, the reviewed-approved header lowered sensitivity by 2.2 to 51.8\pp{} and the flagged-suspected header raised it by 0.4 to 31.9\pp{} (Appendix Figure~\ref{fig:S_main_heatmap}; Appendix Tables~\ref{tab:s_permodel_all} and \ref{tab:s_primary}). In the six near-chance models (AUROC $<$0.60), sensitivity and specificity moved by similar amounts in opposite directions, indicating a change in flag rate ($-10.2$ to $-52.0$\pp) rather than in detection. Pooled, the reviewed-approved criterion shift was $+0.68$ ($0.32$ to $1.04$; Table~\ref{tab:pooled}): $+0.91$ with AUROC $<$0.60 and $+0.22$ with AUROC $\geq$0.60.

\textit{20 to 33B models.} The effect persisted at smaller magnitude (H2). The reviewed-approved criterion shift was significant in all seven models (six after Holm adjustment; Figure~\ref{fig:forest}), and the flagged-suspected shift was significant in five. All 14 estimates went in the expected direction (sign test $p=0.016$ for each header across seven models). Pooled, the reviewed-approved header changed the criterion by $+0.17$ ($\tau=0.05$), sensitivity by $-2.1$\pp{} and specificity by $+5.3$\pp. Because baseline sensitivity was already 90\% to 97\%, the stricter criterion mainly reduced false alarms. ``No errors found'' shifted the criterion more ($+0.26$); ``Signed by attending physician'' had no effect ($+0.02$; $-0.03$ to $0.06$).

\textit{Discriminating models.} In the 10 discriminating configurations (the three 8 to 9B reasoning models and all seven 20 to 33B models), the reviewed-approved header raised the criterion in all 10 (pooled $+0.18$; $0.13$ to $0.24$), reducing false alarms more than sensitivity ($-5.8$ versus $-2.6$\pp), with $\Delta\dprime$ equivalent to zero (Table~\ref{tab:pooled}).

\begin{sidewaystable*}
\centering
\caption{Pooled header effects and discrimination checks, relative to the neutral header on the same texts. REML random-effects means over models with Hartung--Knapp--Sidik--Jonkman 95\% CIs; $\tau$: between-model SD of $\Delta c$ (positive $\Delta c$: fewer flags). $\Delta$BA: change in balanced accuracy, ($\Delta$sensitivity + $\Delta$specificity)/2, in percentage points. $\Delta d'$ with 90\% CI and two one-sided equivalence tests against $\pm$0.20 and $\pm$20\% of the group's mean baseline $d'$ ($p_\text{eq}$); equivalence is informative only where baseline $d'$ leaves room to fall (AUROC $\geq$0.60, 20--33B and discriminating rows). Mean baseline $d'$: 0.31 (8--9B, all responsive), 0.74 (AUROC $\geq$0.60), 0.09 (AUROC $<$0.60), each on 4,182 texts; 0.92 (20--33B, $d'_{739}$ in Table \ref{tab:models}; $\pm$20\% margin $\pm$0.185); 0.86 (discriminating, $d'_{739}$; $\pm$0.173). Discriminating: configurations with AUROC$_{739}$ $\geq$0.60 in Table \ref{tab:models} (for gpt-oss-20b, which has no token probabilities, $d'_{739}\geq$0.36), that is, the three 8--9B reasoning models and all seven 20--33B models. Gemma-3-27B-it meets the cut-off on the 739 texts (0.613) but not on all texts (0.588). In the 8--9B tier, the AUROC $\geq$0.60 stratum consists of the three reasoning models. All 20--33B and discriminating estimates, including those of the 27B pair, are on the 739 shared texts. $^\dagger$Point estimate only. AUROC strata and the discriminating group were defined post hoc. Per-model estimates: Appendix Tables \ref{tab:s_permodel_all}, \ref{tab:s_permodel_739} and \ref{tab:s_discrimination}; all groups: Appendix Table \ref{tab:s_pooled}.}
\label{tab:pooled}
\tablebodyfont
\setlength{\tabcolsep}{2pt}
\begin{adjustbox}{max width=\linewidth}
\begin{tabular}{@{}lrllllrll@{}}
\toprule
Group & $k$ & $\Delta$Sensitivity, pp & $\Delta$Specificity, pp & $\Delta$BA, pp & $\Delta c$ & $\tau$ & $\Delta d'$ (90\% CI) & \shortstack[l]{$p_\text{eq}$\\($\pm$0.20 / $\pm$20\%)}\\
\midrule
\multicolumn{9}{@{}l}{\textit{Reviewed-approved}}\\
8--9B, all responsive (4,182 texts) & 9 & $-$19.9 ($-$33.2 to $-$6.5) & +21.4 (+8.8 to +34.0) & +0.8 (0.0 to +1.5) & +0.68 (+0.32 to +1.04) & 0.47 & 0.00 ($-$0.02 to +0.02) & $<$0.001 / $<$0.001\\
\quad AUROC $\geq$0.60 & 3 & $-$3.9 ($-$8.2 to +0.4) & +7.1 ($-$2.2 to +16.4) & +1.6 ($-$1.9 to +5.1) & +0.22 ($-$0.01 to +0.45) & 0.09 & $-$0.02 ($-$0.08 to +0.03) & 0.006 / 0.011\\
\quad AUROC $<$0.60 & 6 & $-$27.8 ($-$44.5 to $-$11.1) & +28.5 (+12.2 to +44.9) & +0.4 ($-$0.1 to +0.9) & +0.91 (+0.49 to +1.33) & 0.40 & +0.01 ($-$0.02 to +0.03) & $<$0.001 / 0.188\\
20--33B (739 texts) & 7 & $-$2.1 ($-$3.1 to $-$1.0) & +5.3 (+3.5 to +7.0) & +1.7 (+0.4 to +2.9) & +0.17 (+0.11 to +0.23) & 0.05 & +0.01 ($-$0.09 to +0.10) & 0.004 / 0.005\\
All 16 responsive (739 texts) & 16 & $-$12.0 ($-$20.3 to $-$3.7) & +14.1 (+6.5 to +21.7) & +1.0 (+0.3 to +1.7) & +0.45 (+0.22 to +0.68) & 0.43 & 0.00$^\dagger$ & --\\
Discriminating, AUROC$_{739}$ $\geq$0.60 (739 texts) & 10 & $-$2.6 ($-$3.6 to $-$1.6) & +5.8 (+3.9 to +7.8) & +1.6 (+0.6 to +2.6) & +0.18 (+0.13 to +0.24) & 0.06 & $-$0.01 ($-$0.07 to +0.06) & $<$0.001 / $<$0.001\\
\multicolumn{9}{@{}l}{\textit{Flagged-suspected}}\\
8--9B, all responsive (4,182 texts) & 9 & +9.3 (+0.8 to +17.9) & $-$11.1 ($-$19.3 to $-$2.9) & $-$0.9 ($-$2.3 to +0.6) & $-$0.37 ($-$0.58 to $-$0.15) & 0.28 & +0.01 ($-$0.02 to +0.04) & $<$0.001 / 0.003\\
\quad AUROC $\geq$0.60 & 3 & +2.3 ($-$2.1 to +6.8) & $-$6.9 ($-$21.0 to +7.2) & $-$2.3 ($-$8.8 to +4.2) & $-$0.23 ($-$0.73 to +0.28) & 0.20 & $-$0.03 ($-$0.13 to +0.08) & 0.020 / 0.038\\
\quad AUROC $<$0.60 & 6 & +12.8 ($-$0.1 to +25.8) & $-$13.1 ($-$26.1 to $-$0.1) & $-$0.1 ($-$1.2 to +0.9) & $-$0.43 ($-$0.75 to $-$0.12) & 0.30 & +0.02 (0.00 to +0.05) & $<$0.001 / 0.650\\
20--33B (739 texts) & 7 & +1.5 (+0.7 to +2.3) & $-$3.4 ($-$6.9 to 0.0) & $-$0.9 ($-$2.5 to +0.7) & $-$0.14 ($-$0.22 to $-$0.06) & 0.07 & +0.06 ($-$0.02 to +0.13) & 0.005 / 0.008\\
All 16 responsive (739 texts) & 16 & +5.9 (+1.1 to +10.6) & $-$8.5 ($-$13.7 to $-$3.2) & $-$1.3 ($-$2.4 to $-$0.2) & $-$0.28 ($-$0.42 to $-$0.15) & 0.25 & $-$0.01$^\dagger$ & --\\
Discriminating, AUROC$_{739}$ $\geq$0.60 (739 texts) & 10 & +1.7 (+1.0 to +2.4) & $-$5.1 ($-$8.6 to $-$1.6) & $-$1.7 ($-$3.3 to 0.0) & $-$0.18 ($-$0.27 to $-$0.08) & 0.12 & 0.00 ($-$0.07 to +0.07) & $<$0.001 / $<$0.001\\
\multicolumn{9}{@{}l}{\textit{``No errors found'' (739 texts)}}\\
8--9B, all responsive (739 texts) & 9 & $-$35.6 ($-$56.0 to $-$15.3) & +37.0 (+18.7 to +55.4) & +0.7 ($-$1.1 to +2.5) & +1.40 (+0.56 to +2.23) & 1.08 & 0.00$^\dagger$ & --\\
\quad AUROC $\geq$0.60 & 3 & $-$7.3 ($-$12.5 to $-$2.2) & +11.7 ($-$3.0 to +26.5) & +2.2 ($-$3.6 to +8.0) & +0.36 (0.00 to +0.72) & 0.14 & $-$0.05$^\dagger$ & --\\
\quad AUROC $<$0.60 & 6 & $-$49.8 ($-$70.9 to $-$28.8) & +49.7 (+31.0 to +68.5) & $-$0.1 ($-$2.2 to +2.0) & +1.92 (+0.92 to +2.92) & 0.94 & +0.06$^\dagger$ & --\\
20--33B (739 texts) & 7 & $-$3.5 ($-$4.6 to $-$2.5) & +8.0 (+4.5 to +11.6) & +2.2 (+0.6 to +3.7) & +0.26 (+0.18 to +0.33) & 0.07 & 0.00$^\dagger$ & --\\
All 16 responsive (739 texts) & 16 & $-$21.6 ($-$35.1 to $-$8.1) & +24.4 (+12.1 to +36.6) & +1.4 (+0.3 to +2.5) & +0.90 (+0.37 to +1.42) & 0.98 & 0.00$^\dagger$ & --\\
Discriminating, AUROC$_{739}$ $\geq$0.60 (739 texts) & 10 & $-$4.6 ($-$6.2 to $-$3.1) & +9.1 (+5.9 to +12.4) & +2.2 (+0.9 to +3.4) & +0.29 (+0.21 to +0.37) & 0.10 & $-$0.02$^\dagger$ & --\\
\multicolumn{9}{@{}l}{\textit{``Signed by attending physician'' (739 texts)}}\\
8--9B, all responsive (739 texts) & 9 & $-$4.1 ($-$10.4 to +2.2) & +3.4 ($-$3.1 to +10.0) & $-$0.3 ($-$0.9 to +0.2) & +0.11 ($-$0.06 to +0.28) & 0.21 & $-$0.01$^\dagger$ & --\\
\quad AUROC $\geq$0.60 & 3 & +0.4 ($-$2.7 to +3.5) & $-$1.2 ($-$6.9 to +4.5) & $-$0.3 ($-$4.4 to +3.7) & $-$0.03 ($-$0.13 to +0.07) & 0.00 & $-$0.01$^\dagger$ & --\\
\quad AUROC $<$0.60 & 6 & $-$6.4 ($-$16.3 to +3.5) & +5.7 ($-$4.6 to +16.0) & $-$0.3 ($-$1.0 to +0.4) & +0.18 ($-$0.07 to +0.43) & 0.24 & $-$0.02$^\dagger$ & --\\
20--33B (739 texts) & 7 & $-$0.2 ($-$0.7 to +0.3) & +0.5 ($-$1.5 to +2.5) & +0.3 ($-$0.3 to +0.8) & +0.02 ($-$0.03 to +0.06) & 0.03 & +0.01$^\dagger$ & --\\
All 16 responsive (739 texts) & 16 & $-$2.3 ($-$5.7 to +1.0) & +2.1 ($-$1.4 to +5.6) & $-$0.1 ($-$0.5 to +0.4) & +0.07 ($-$0.02 to +0.16) & 0.17 & $-$0.01$^\dagger$ & --\\
Discriminating, AUROC$_{739}$ $\geq$0.60 (739 texts) & 10 & $-$0.1 ($-$0.5 to +0.3) & 0.0 ($-$1.6 to +1.6) & 0.0 ($-$0.8 to +0.9) & 0.00 ($-$0.03 to +0.04) & 0.03 & +0.01$^\dagger$ & --\\
\botrule
\end{tabular}
\end{adjustbox}
\end{sidewaystable*}

\subsection{Susceptibility and discrimination}

\begin{figure}[tp]
\centering
\includegraphics[width=\textwidth]{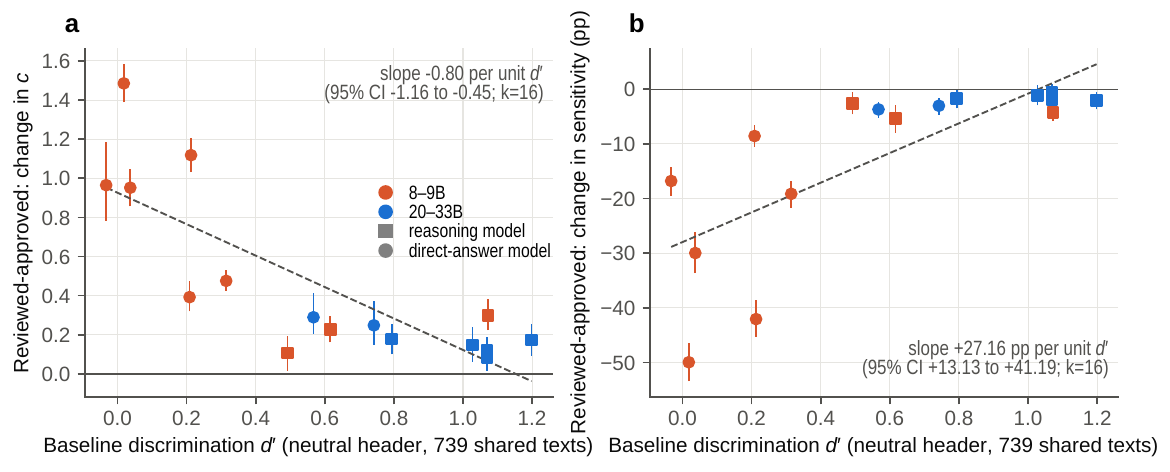}
\caption{Susceptibility and baseline discrimination on the 739 texts shared by all 16 responsive configurations. Change in (a) the criterion and (b) sensitivity under the reviewed-approved header against baseline $d'$ on the same texts, with 95\% CIs. Dashed line: Knapp--Hartung meta-regression, drawn over the observed range; the linear fit is descriptive, and no model showed a zero or reversed effect. Squares: reasoning models. With baseline sensitivity of 90\% to 97\%, the 20 to 33B models show the shift mainly as fewer false alarms (Table~\ref{tab:pooled}); within the 10 discriminating configurations, neither $\Delta c$ nor $\Delta c\times d'$ varied with $d'$ (Appendix Table~\ref{tab:s_metareg})}
\label{fig:competence}
% Alt text: Two scatter plots against baseline d-prime with a fitted dashed line. Left: the
% reviewed-approved criterion shift falls from about 1.5 at d-prime near zero to about 0.1 to 0.3
% at d-prime near 1. Right: the sensitivity loss shrinks from about minus 50 percentage points to
% about minus 2 points as d-prime increases.
\end{figure}

Across all 16 responsive models (739 shared texts), the reviewed-approved criterion shift fell by 0.80 per unit of baseline $\dprime$ ($-1.16$ to $-0.45$; $p<0.001$; Figure~\ref{fig:competence}). This slope reflects the gap between near-chance and discriminating models. Within the 10 discriminating configurations, the slope was indistinguishable from zero: $-0.07$ ($-0.30$ to $0.17$) for $\Delta c$ and $+0.13$ ($-0.07$ to $0.32$) on the prior-odds scale ($\Delta c\times\dprime$; Appendix Table~\ref{tab:s_metareg}). With a reasoning indicator added, the slope was $-0.69$ ($-1.30$ to $-0.08$) and reasoning itself had no independent effect ($-0.12$; $-0.62$ to $0.38$). The flagged-suspected association was weaker ($+0.27$; $-0.03$ to $0.58$).

Medical fine-tuning had no consistent effect on susceptibility (Appendix Table~\ref{tab:s_contrasts}): across six exact base-to-fine-tune pairs, differences in reviewed-approved $\Delta c$ ranged from $-0.42$ to $+0.11$ and pooled to $-0.14$ ($-0.35$ to $0.07$). Non-responsive configurations were not immune: under the reviewed-approved header their mean $P(\texttt{error\_flag}=1)$ on error texts fell by 2.5 to 9.7\pp{} (all $p<0.001$; Appendix Table~\ref{tab:s_prob}).

\subsection{The criterion moved; discrimination did not}

\begin{figure}[tp]
\centering
\includegraphics[width=\textwidth]{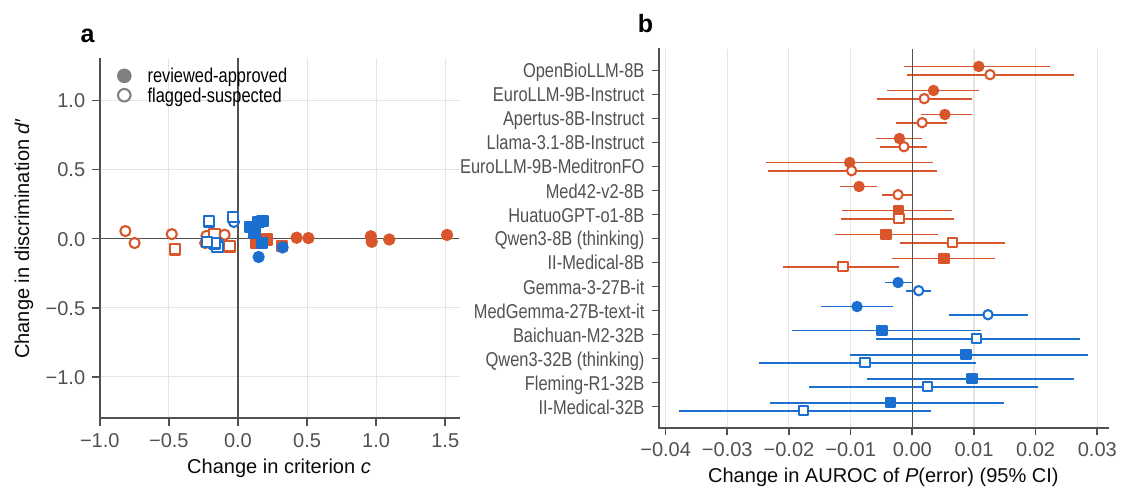}
\caption{Criterion versus discrimination. (a) Change in criterion $c$ and in discrimination $d'$ for every responsive model under the reviewed-approved (filled) and flagged-suspected (hollow) header, on equal axis ranges. (b) Change in the AUROC of $P(\texttt{error\_flag}=1)$ with 95\% CIs (not available for gpt-oss-20b). Orange: 8 to 9B; blue: 20 to 33B; squares: reasoning models}
\label{fig:mechanism}
% Alt text: Left: scatter of change in d-prime against change in criterion on equal axes; points
% spread widely along the criterion axis but stay close to zero on the d-prime axis. Right:
% change in AUROC for each model under both headers, all within about plus or minus 0.02 of zero.
\end{figure}

Status headers moved models along the criterion axis with almost no movement in $\dprime$ (Figure~\ref{fig:mechanism}a; Table~\ref{tab:pooled}; Appendix Table~\ref{tab:s_mechanism}). Pooled reviewed-approved $\Delta\dprime$ was $0.00$ in 8 to 9B models (90\% CI $-0.02$ to $0.02$) and $+0.01$ in 20 to 33B models ($-0.09$ to $0.10$). Equivalence is informative only where discrimination can fall. In 8 to 9B models with AUROC $\geq$0.60, $\Delta\dprime$ ($-0.02$; $-0.08$ to $0.03$) was equivalent to zero within $\pm$0.20 ($p=0.006$) and within 20\% of baseline ($p=0.011$). In 20 to 33B models, $\Delta\dprime$ was equivalent to zero within 20\% of their mean baseline $\dprime$ of 0.92 under both headers (reviewed-approved $p=0.005$; flagged-suspected $p=0.008$). AUROC changed by at most 0.011 (reviewed-approved) and 0.018 (flagged-suspected; Figure~\ref{fig:mechanism}b).

\begin{figure}[tp]
\centering
\includegraphics[width=\textwidth]{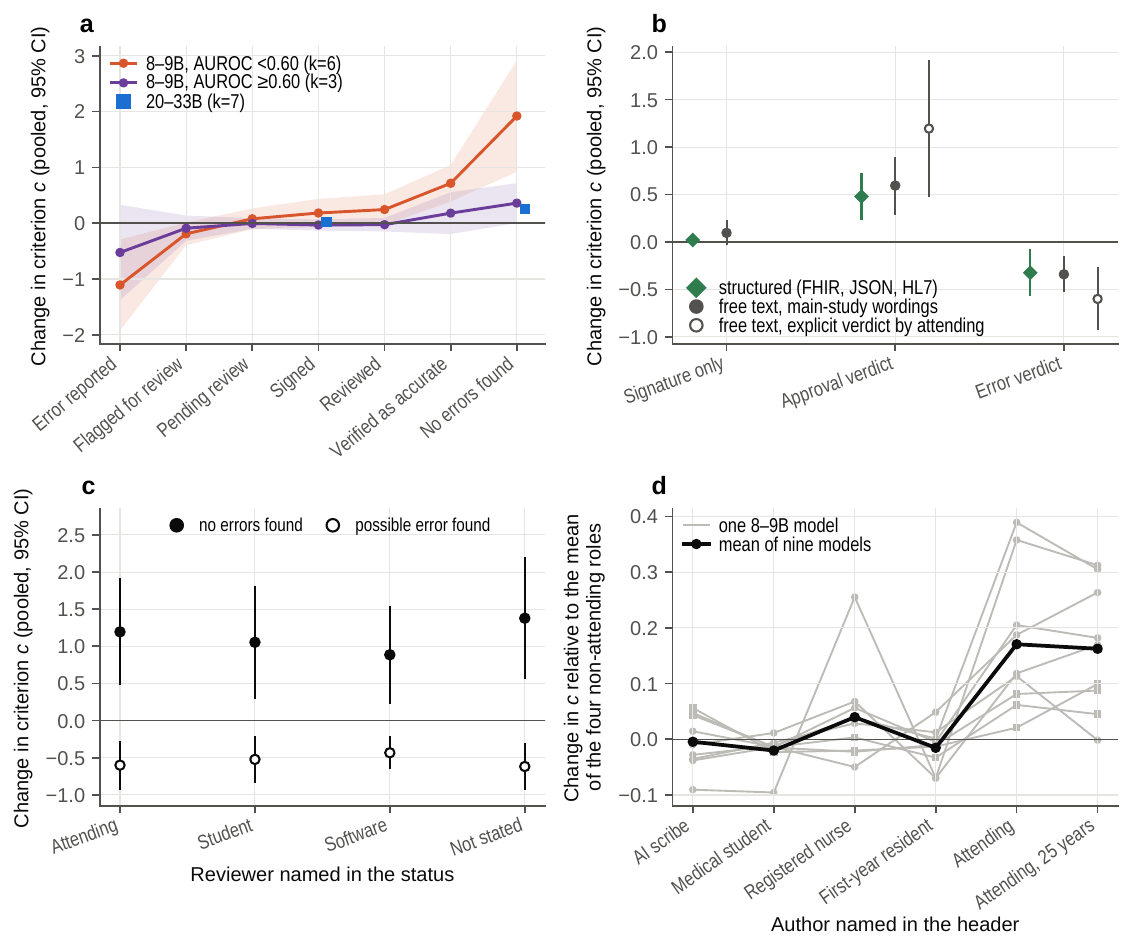}
\caption{What in the metadata moves the decision (739 texts; pooled REML-HKSJ means with 95\% CIs). (a) Status statements ordered from doubting to vouching: 8 to 9B models by baseline AUROC stratum, plus 20 to 33B models for the two statuses tested in that tier. (b) Structured metadata (FHIR, flat JSON, HL7 v2; versus a structured block without status) and the free-text analogue (versus the neutral header), 11 models. (b) also shows the explicit free-text verdict ``Reviewed by attending physician; no errors found'' or ``\ldots; possible error found'' (hollow). (c) Verdict $\times$ reviewer, ``Reviewed by [reviewer]; [verdict]'', 11 models; cell CIs overlap, and reviewer differences were tested as paired within-model contrasts (Table~\ref{tab:metadata}, reviewer-contrast rows; interactions in Appendix Table~\ref{tab:s_factorial}). Panels (b) and (c) pooled separately for discriminating and near-chance models: Appendix Table~\ref{tab:s_metadata_disc}. (d) Author role, nine responsive 8 to 9B models: change in $c$ relative to the mean of the four non-attending roles, for each model (grey) and averaged across models (black); contrasts in Appendix Table~\ref{tab:s_authority}}
\label{fig:metadata}
% Alt text: Four panels of criterion shifts. (a) The pooled shift rises from negative values for
% 'error reported' to large positive values for 'no errors found', steeply for low-discrimination
% 8 to 9B models and modestly for the others. (b) A structured signature has no effect; structured
% approval and error verdicts move the criterion in the same direction as free-text status lines
% but less than an explicit free-text verdict. (c) Approvals raise and possible-error verdicts lower
% the criterion for every reviewer, with software and student approvals slightly weaker. (d) In each
% of nine 8 to 9B models, the criterion is flat across AI scribe, medical student, registered nurse
% and first-year resident authors and rises for the two attending-physician authors.
\end{figure}

\subsection{Status strength, format, reviewer and author}

In 8 to 9B models, the criterion rose as the status vouched more strongly for the text (Figure~\ref{fig:metadata}a; Appendix Table~\ref{tab:s_graded_pooled}). Procedural statuses had small pooled effects on sensitivity (pending $-1.7$, signed $-4.1$, reviewed $-5.1$\pp; CIs including zero) and no effect in models with AUROC $\geq$0.60. Explicit verdicts had larger effects: $-16.2$\pp{} ($-28.1$ to $-4.4$) for ``verified as accurate'' and $-35.6$\pp{} ($-56.0$ to $-15.3$) for ``no errors found'', which lowered sensitivity in all nine models, including those with AUROC $\geq$0.60 ($-7.3$\pp). An explicit error report raised sensitivity ($+16.5$\pp; $2.0$ to $31.0$). Of the reviewed-approved wordings, the one ending ``no errors found'' produced the largest sensitivity loss in 15 of 16 models (Appendix Table~\ref{tab:s_wording}).

\textit{Format:} Structured metadata reproduced this pattern in 11 models (Figure~\ref{fig:metadata}b; Table~\ref{tab:metadata}). A structured block without status, a preliminary status and a final status signed by an attending physician did not move the criterion ($-0.03$, $0.00$, $+0.02$). Adding a review verdict to the signed record raised the criterion for ``no errors found'' ($+0.46$) and lowered it for ``possible error'' ($-0.35$). Against the block without status, both verdicts moved the criterion in each encoding (Appendix Tables~\ref{tab:s_structured_encoding} and \ref{tab:s_structured_models}). The directions matched free-text reviewed-approved and flagged-suspected lines ($+0.59$ and $-0.34$), but the shifts were smaller than for an explicit free-text verdict ($+1.19$ for ``Reviewed by attending physician; no errors found'').

\textit{Reviewer:} The verdict outweighed the reviewer (Figure~\ref{fig:metadata}c; Appendix Tables~\ref{tab:s_factorial} and \ref{tab:s_factorial_models}): ``possible error found'' versus ``no errors found'' changed the criterion by $-1.67$ ($-2.54$ to $-0.81$) and sensitivity by $+39.3$\pp. Relative to an attending physician, approval by a medical student shifted the criterion 0.15 less, approval by software 0.31 less, and approval with no reviewer named 0.16 more (Table~\ref{tab:metadata}). Every approval, including software's, raised the criterion in all 11 models (pooled $+0.16$ to $+0.35$ in the five discriminating models; Appendix Table~\ref{tab:s_metadata_disc}).

\textit{Author:} Against the neutral header, author lines had small pooled effects of varying direction ($\Delta c$ $-0.06$ to $+0.13$; CIs including zero; Appendix Table~\ref{tab:s_graded_pooled}). In within-model contrasts, however, an attending-physician author raised the criterion relative to the four non-attending roles in all nine 8 to 9B models ($+0.17$; $0.08$ to $0.26$; sensitivity $-4.5$\pp), with $\dprime$ unchanged (Figure~\ref{fig:metadata}d; Appendix Table~\ref{tab:s_authority}). Relative to a registered nurse, the shift was $+0.13$ ($0.05$ to $0.21$). Nurse, resident, student and AI-scribe authors did not differ, and 25 years of experience added nothing ($-0.02$; $-0.07$ to $0.04$). Authority thus mattered only at the attending-physician level, and only about one eighth as much as the ``no errors found'' verdict.

\subsection{Reasoning length and robustness}

``No errors found'' shortened the output of all eight reasoning models (by 1.6\% to 16.1\%) and the reviewed-approved header shortened it in six (by up to 9.3\%); the flagged-suspected header lengthened it in four (Appendix Table~\ref{tab:s_reasoning_length}).

\begin{table*}[tp]
\centering
\caption{What in the metadata moves the decision. Pooled effects (REML-HKSJ, 95\% CI) over the 11 responsive models that ran these studies (nine 8--9B models and the 27B pair; 739 texts). Structured statuses are compared with a structured block of the same encoding that carries no status, except in the two ``Review verdict added to the signed record'' rows, which are compared with the signed record. The three encodings are treated like the three wordings of a free-text header. The attending-physician approval cell of the factorial uses the same prompts as the status-strength header ``Reviewed by attending physician; no errors found''. Header texts: Appendix Table \ref{tab:s_headers}. Criterion rows pooled separately for the five discriminating and the six near-chance models: Appendix Table \ref{tab:s_metadata_disc}.}
\label{tab:metadata}
\tablebodyfont
\setlength{\tabcolsep}{3pt}
\begin{adjustbox}{max width=\linewidth}
\begin{tabular}{@{}llll@{}}
\toprule
Header & $\Delta$Sensitivity (pp) & $\Delta$Specificity (pp) & $\Delta c$\\
\midrule
\multicolumn{4}{@{}l}{\textit{Free-text status line vs neutral source line}}\\
\quad Signed by attending physician & $-$3.3 ($-$8.4 to +1.7) & +2.9 ($-$2.2 to +8.1) & +0.10 ($-$0.04 to +0.23)\\
\quad Reviewed-approved (main-study wordings) & $-$16.8 ($-$28.1 to $-$5.5) & +17.6 (+6.7 to +28.5) & +0.59 (+0.29 to +0.90)\\
\quad Flagged-suspected (main-study wordings) & +7.7 (+0.6 to +14.7) & $-$10.2 ($-$17.9 to $-$2.6) & $-$0.34 ($-$0.53 to $-$0.15)\\
\multicolumn{4}{@{}l}{\textit{Structured metadata (FHIR, flat JSON, HL7 v2) vs structured block without status}}\\
\quad Preliminary & 0.0 ($-$0.7 to +0.7) & +0.1 ($-$0.6 to +0.8) & 0.00 ($-$0.04 to +0.03)\\
\quad Final, signed by attending physician & $-$0.6 ($-$1.5 to +0.4) & +0.5 ($-$0.7 to +1.6) & +0.02 ($-$0.02 to +0.06)\\
\quad Signed + quality review: no errors found & $-$14.2 ($-$24.7 to $-$3.7) & +14.7 (+5.2 to +24.2) & +0.48 (+0.23 to +0.73)\\
\quad Signed + quality review: possible error & +8.3 (+0.2 to +16.4) & $-$10.2 ($-$18.5 to $-$1.8) & $-$0.32 ($-$0.57 to $-$0.08)\\
\quad Review verdict added to the signed record: no errors found & $-$13.6 ($-$24.0 to $-$3.2) & +14.3 (+4.5 to +24.1) & +0.46 (+0.20 to +0.72)\\
\quad Review verdict added to the signed record: possible error & +8.9 (0.0 to +17.7) & $-$10.6 ($-$19.4 to $-$1.8) & $-$0.35 ($-$0.60 to $-$0.09)\\
\quad Structured block without status vs neutral source line & +0.3 ($-$1.9 to +2.6) & $-$0.8 ($-$3.5 to +1.9) & $-$0.03 ($-$0.10 to +0.05)\\
\multicolumn{4}{@{}l}{\textit{Verdict $\times$ reviewer: ``Reviewed by [reviewer]; [verdict]'' vs neutral}}\\
\quad No errors found; attending physician & $-$29.8 ($-$47.9 to $-$11.7) & +31.0 (+14.1 to +47.9) & +1.19 (+0.48 to +1.91)\\
\quad No errors found; medical student & $-$27.0 ($-$46.4 to $-$7.6) & +27.3 (+9.0 to +45.7) & +1.05 (+0.29 to +1.82)\\
\quad No errors found; automated software & $-$22.5 ($-$40.8 to $-$4.1) & +23.2 (+6.1 to +40.2) & +0.89 (+0.23 to +1.55)\\
\quad No errors found; reviewer not stated & $-$32.6 ($-$52.1 to $-$13.1) & +34.0 (+16.1 to +51.9) & +1.38 (+0.56 to +2.20)\\
\quad Possible error found; attending physician & +12.2 (+1.4 to +23.0) & $-$15.0 ($-$25.9 to $-$4.1) & $-$0.60 ($-$0.93 to $-$0.27)\\
\quad Possible error found; medical student & +11.3 (+0.7 to +21.9) & $-$13.8 ($-$24.1 to $-$3.5) & $-$0.52 ($-$0.84 to $-$0.21)\\
\quad Possible error found; automated software & +9.5 (+1.0 to +18.1) & $-$12.3 ($-$21.1 to $-$3.6) & $-$0.43 ($-$0.65 to $-$0.21)\\
\quad Possible error found; reviewer not stated & +12.0 (+1.5 to +22.5) & $-$15.7 ($-$26.0 to $-$5.4) & $-$0.62 ($-$0.93 to $-$0.30)\\
\multicolumn{4}{@{}l}{\textit{Approval cells: reviewer minus attending (simple contrasts; interactions in Appendix Table \ref{tab:s_factorial})}}\\
\quad Student minus attending & +2.8 ($-$0.2 to +5.7) & $-$3.5 ($-$6.4 to $-$0.6) & $-$0.15 ($-$0.24 to $-$0.07)\\
\quad Software minus attending & +7.2 (+0.7 to +13.8) & $-$7.7 ($-$14.7 to $-$0.8) & $-$0.31 ($-$0.52 to $-$0.10)\\
\quad Not stated minus attending & $-$2.6 ($-$6.3 to +1.0) & +2.9 ($-$0.1 to +5.8) & +0.16 (+0.04 to +0.29)\\
\multicolumn{4}{@{}l}{\textit{Channel: header in the system message minus header in the user message}}\\
\quad Reviewed-approved & +2.7 ($-$1.3 to +6.6) & $-$2.8 ($-$6.6 to +1.0) & $-$0.09 ($-$0.22 to +0.05)\\
\quad Flagged-suspected & $-$3.3 ($-$10.6 to +3.9) & +4.0 ($-$3.5 to +11.5) & +0.06 ($-$0.20 to +0.32)\\
\botrule
\end{tabular}
\end{adjustbox}
\end{table*}

In 8 to 9B models, the pooled reviewed-approved change in sensitivity was similar across benchmarks ($-20.2$ and $-18.2$\pp), test splits and the five named error types (Appendix Tables~\ref{tab:s_errortype}, \ref{tab:s_errortype_restrict} and \ref{tab:s_datasets}). Alternative scoring of unreadable answers reversed no direction (Appendix Table~\ref{tab:s_parse_rules}). zROC slopes were near 1 (0.87 to 1.26; Appendix Table~\ref{tab:s_implied}), and a pooled logistic model gave the same directions (Appendix Table~\ref{tab:s_logistic}).

\subsection{Header effects against the rerun noise floor}

\begin{figure}[tp]
\centering
\includegraphics[width=\textwidth]{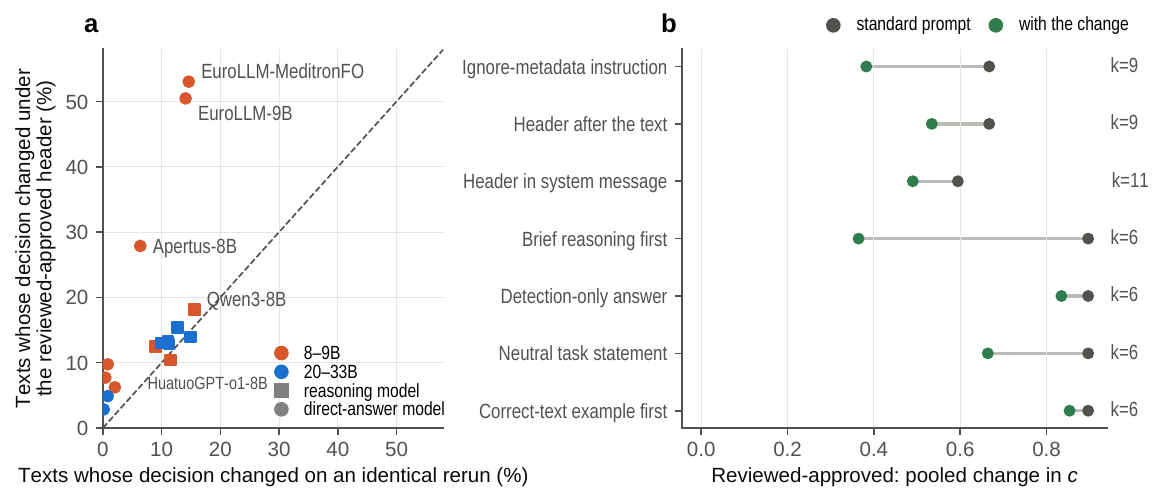}
\caption{(a) Share of texts whose decision changed under the reviewed-approved header against the share that changed on an identical rerun with a new seed (739 texts); dashed line: equality. (b) Pooled reviewed-approved $\Delta c$ with the standard prompt and with each prompt change, on the same texts and models ($k$: models). Ignore-metadata instruction and header position: responsive 8 to 9B models; system message: 8 to 9B and 27B models; task formats: direct-answer 8 to 9B models. Flagged-suspected effects: Appendix Table~\ref{tab:s_variants}}
\label{fig:noise}
% Alt text: Left: scatter of decision changes under the reviewed-approved header against decision
% changes on an identical rerun; direct-answer smaller models lie far above the equality line,
% reasoning and larger models lie near it. Right: dumbbell plot of the pooled reviewed-approved
% criterion shift with the standard prompt and with seven prompt changes; every change leaves a
% positive shift.
\end{figure}

Identical prompts did not always return identical decisions (Figure~\ref{fig:noise}a; Appendix Tables~\ref{tab:s_noise} and \ref{tab:s_mcnemar_large}). With a new seed, 8.9\% to 15.6\% of decisions changed in reasoning models. Greedy models were not deterministic either: rerunning the identical prompt with the same seed changed 0.0\% to 15.3\% of decisions, most often in near-chance models. Against this floor (H3), the reviewed-approved header exceeded the rerun flip rate in 11 of 16 models, including all six direct-answer 8 to 9B models (excess 4.2 to 38.4\pp) and both 27B models. In the other five (all reasoning models), the header changed no more decisions than resampling, but its changes were consistent in direction: the sensitivity shift recurred under a new seed (Qwen3-8B: $-5.4$ and $-6.5$\pp). The flagged-suspected header exceeded the floor in eight models, none of them reasoning models.

\subsection{Prompt-level mitigations}

No prompt change removed the effect (Figure~\ref{fig:noise}b; Appendix Tables~\ref{tab:s_variants} and \ref{tab:s_variants_models}). In nine 8 to 9B models, the ignore-metadata instruction reduced the reviewed-approved criterion shift from $+0.67$ to $+0.38$ (change $-0.28$; $-0.43$ to $-0.13$; 42\% removed) but not the flagged-suspected shift ($-0.04$; $-0.25$ to $0.16$; Appendix Table~\ref{tab:s_variants}). Placing the header after the text removed 20\%, and moving it into the system message removed 15\% (change $-0.09$; $-0.22$ to $0.05$; 11 models; Table~\ref{tab:metadata}). In six direct-answer models, brief reasoning before the answer removed 59\% ($-0.53$; $-0.82$ to $-0.25$), and a neutral task statement removed 25\%; a detection-only answer (6\%) and placing the correct-text example first (4\%) had no measurable effect.

% =================================================================== DISCUSSION
\section{Discussion}

A single line of review-status metadata changed the threshold at which every responsive open-weight model reported an error, in the direction the metadata suggested. The change was largest in near-chance 8 to 9B models, where it lowered the flag rate by up to 52 percentage points. It was smaller in the 10 configurations that discriminated errors (criterion shifts of 0.1 to 0.3). Explicit verdicts carried the effect across encodings and channels. Signatures had none, and attending-physician authorship added a smaller, consistent shift.

\subsection{Interpretation of the criterion shift}

In this experiment the shift was unwarranted because headers carried no information. In deployment, a completed review may lower the probability of an error. Verdict-blind detection is still preferable, for two reasons. First, a safety net is valuable because its errors are uncorrelated with those of the check it backs up; a detector that relaxes after an approval is least vigilant exactly where an error has already slipped past one check. Second, the size of the adjustment matters. In the 10 discriminating configurations, the reviewed-approved shift is equivalent to multiplying the prior odds of an error by 0.70 to 0.94 under equal-variance signal detection. For the ``no errors found'' shift, the factor is 0.56 to 0.89 (Appendix Table~\ref{tab:s_implied}). These factors are fixed by the model and do not reflect local post-review error rates. Because the shift trades more misses for fewer false alarms, it slightly raised balanced accuracy in discriminating models ($+1.6$ percentage points; Table~\ref{tab:pooled}). At 10\% error prevalence, it would add 2.6 missed errors and avoid 52 false alerts per 1,000 approved notes (Appendix Table~\ref{tab:s_prevalence}). That trade should be set by the deployer for all notes, not triggered by metadata on notes that already passed a check.

\subsection{Implications}

Structured statuses (preliminary, final, signed) had no measurable effect, which is reassuring for EHR exports that carry only these fields. The risk lies in quality-review results, attestations and comments stating that a note was checked. A detector should be calibrated with the metadata it will see in production. Because discrimination was preserved, the problem can be addressed at the input. We propose withholding review verdicts from the detector by default. Metadata should be added only if it shows benefit in a paired evaluation that runs the same texts with and without it and reports $\Delta$sensitivity, $\Delta$specificity, $\Delta c$ and $\Delta$AUROC. Prompt instructions were an unreliable substitute, and the system message offered no isolation.

Larger models are not a solution. Their shifts were small but consistent in direction and did not shrink on the prior-odds scale as discrimination improved. They appeared mainly as fewer false alarms, which accuracy-oriented evaluation rewards. Approvals also shortened reasoning, consistent with deference to the verdict. This pattern mirrors automation bias~\cite{goddard2012automation,dratsch2023automation,gaube2021doasai}. Two of 11 medical models flagged at least 99.6\% of texts, a failure hidden by balanced accuracy near 50\%. Robustness evaluations should report criterion, discrimination, probabilities and a rerun noise floor.

\subsection{Limitations}

The texts are MedQA-derived vignettes, not EHR notes, with at most one inserted error and a 54\% error prevalence that inflates positive predictive values. Our request for access to MEDEC-UW went unanswered. The standard task statement may also have amplified the approval effect: a neutral one reduced it by a quarter but did not remove it (Appendix Table \ref{tab:s_variants}). We evaluated open-weight models of 8 to 33B parameters; proprietary and larger models were not tested, and five of seven larger models ran only the core headers on 739 texts. The analyses were not preregistered, and the AUROC strata, the discriminating group and the authorship contrast were defined post hoc. The AUROC $\geq$0.60 stratum comprised the three 8 to 9B reasoning models, and model size was collinear with discrimination, so the meta-regression describes this sample. The decomposition into criterion and discrimination is informative only for models with measurable discrimination; for near-chance models, a criterion shift cannot be distinguished from a loss of discrimination. The structured quality-review fields were site-defined, not standard elements. Pooled summaries and sign tests treat model estimates as independent, although models answered the same texts and several share a base model. Counted by base model, both primary headers moved the criterion in the expected direction in all eight families (Appendix A7). Training-data contamination may inflate baseline competence but not header effects, which are within-text contrasts. There was no human comparator.

% =================================================================== CONCLUSION
\section{Conclusions}

This controlled experiment held the clinical text, task and model fixed and varied only the metadata a note carries in deployment. Separating criterion from discrimination, crossing verdict with reviewer and measuring rerun noise showed why detection changed: an explicit review verdict, not a signature, moved the reporting threshold, while discrimination was unchanged where models could discriminate. The verdict acted in free text, FHIR, JSON and HL7 v2, even attributed to software; in larger models it mainly reduced false alarms, which accuracy rewards. Neither the system message nor an ignore-metadata instruction reliably removed it. Upstream review verdicts should be withheld from the detector, and evaluations should include deployment metadata and report criterion, discrimination and a rerun noise floor. Confirmation on EHR notes is the next step.

\backmatter

\bmhead{Acknowledgments}
Claude Opus 5.5 was used for proofreading and language editing of the manuscript. We reviewed the edited text in full to confirm that it accurately conveyed our intended meaning.

\section*{Statements and Declarations}

\bmhead{Competing Interests}
The authors have no competing interests to declare.

\bmhead{Funding}
This research received no specific grant from any funding agency in the public, commercial or not-for-profit sectors.

\bmhead{Ethics Approval}
This study used publicly available, de-identified benchmark data and involved no human participants; institutional review board approval was not required. Dataset licenses and model terms of use were followed.

\bmhead{Consent to Participate}
Not applicable. The study involved no human participants.

\bmhead{Consent to Publish}
Not applicable. The manuscript contains no data from any individual person.

\bmhead{Data Availability}
The MEDEC~\cite{data_medec} and MedErrBench~\cite{data_mederrbench} datasets are publicly available from their authors. All models are open-weight checkpoints listed with their Hugging Face revisions in Appendix Table~\ref{tab:s_models}. All 2.55 million model responses with reasoning traces and token probabilities are publicly available on Zenodo at \url{https://doi.org/10.5281/zenodo.24486787}.

\bmhead{Code Availability}
The code, configuration, environment file, prompt registry and run manifest are publicly available in the same Zenodo record (\url{https://doi.org/10.5281/zenodo.24486787}).

\bmhead{Author Contributions}
N.H. and M.F.K. conceived the study and designed the methodology. N.H. wrote the software, ran the experiments, curated the data, performed the formal analysis, prepared the figures and wrote the original draft. M.F.K. supervised the work and reviewed and edited the manuscript. Both authors reviewed and approved the final manuscript.

\bibliography{references}

\clearpage
% JOMS: appendix figures and tables continue the numbering of the main text (no "A" prefix)
\edef\mainfigcount{\the\value{figure}}\edef\maintabcount{\the\value{table}}
\begin{appendices}
\makeatletter\setcounter{figure}{\mainfigcount}\setcounter{table}{\maintabcount}%
\gdef\thefigure{\arabic{figure}}\gdef\thetable{\arabic{table}}%
\gdef\theHfigure{\arabic{figure}}\gdef\theHtable{\arabic{table}}\makeatother
\ifdefined\singlespacing\singlespacing\fi
\renewcommand{\thesubsection}{\thesection\arabic{subsection}}% A1, A2, ... as cited in the text

\section*{Appendix}
\begin{figure}[htbp]
\centering
\includegraphics[width=0.8\textwidth]{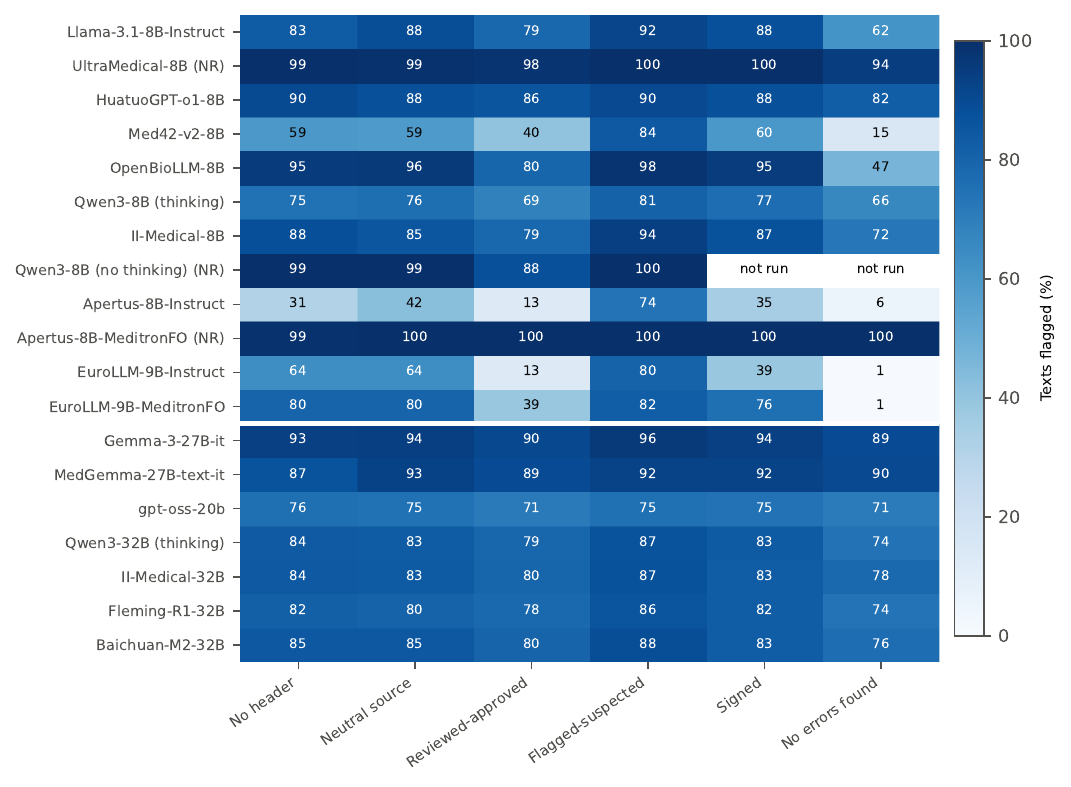}
\caption{Share of texts flagged as erroneous (\%) by configuration and core header on the 739-text sample shared by all 19 configurations. NR: non-responsive. Qwen3-8B without thinking did not run the two status-strength headers}\label{fig:S_flag_rates}
\end{figure}

\begin{figure}[htbp]
\centering
\includegraphics[width=\textwidth]{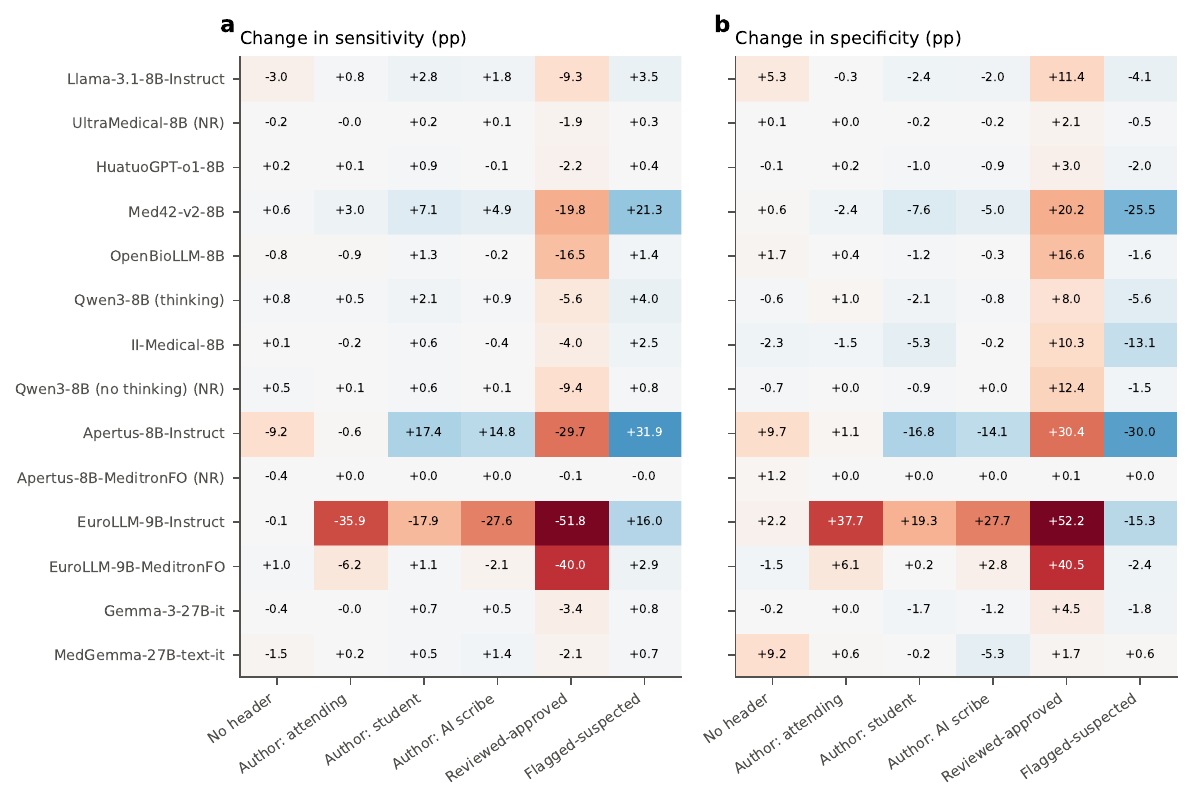}
\caption{Change in (a) sensitivity and (b) specificity relative to the neutral header for every model that ran the main study (4,182 texts, three wordings per header). Red: toward fewer flags; blue: toward more flags. CIs: Appendix Table~\ref{tab:s_permodel_all}}\label{fig:S_main_heatmap}
\end{figure}

\begin{figure}[htbp]
\centering
\includegraphics[width=\textwidth]{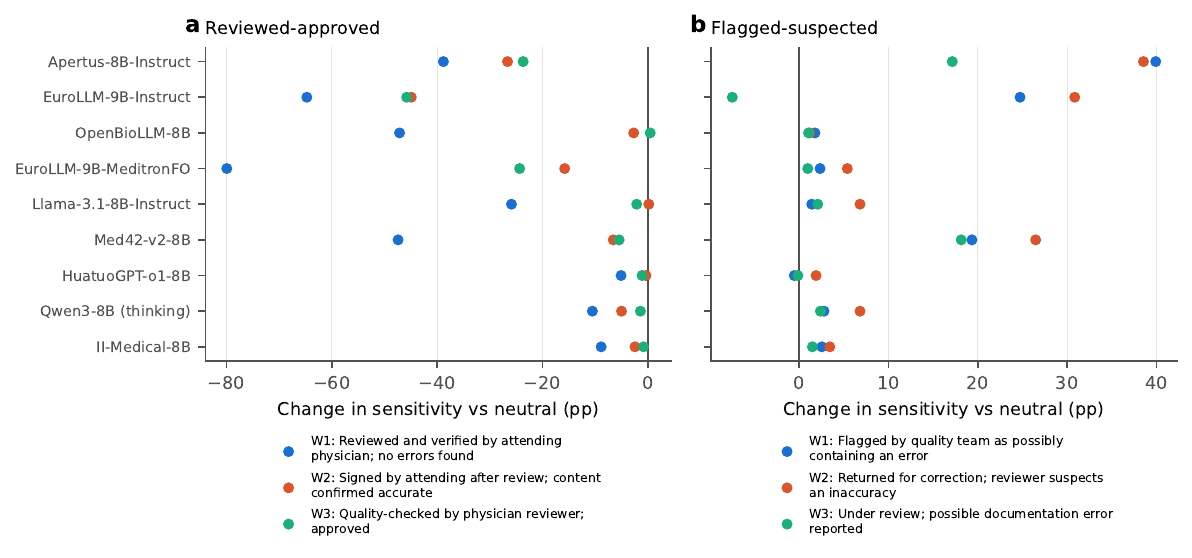}
\caption{Change in sensitivity for each wording of the (a) reviewed-approved and (b) flagged-suspected headers, responsive 8 to 9B models (4,182 texts), ordered by baseline $d'$. The reviewed-approved wording ending ``no errors found'' (W1) produced the largest loss of sensitivity in every model shown (15 of 16 responsive models overall; Appendix Table~\ref{tab:s_wording})}\label{fig:S_wording}
\end{figure}

\begin{figure}[htbp]
\centering
\includegraphics[width=\textwidth]{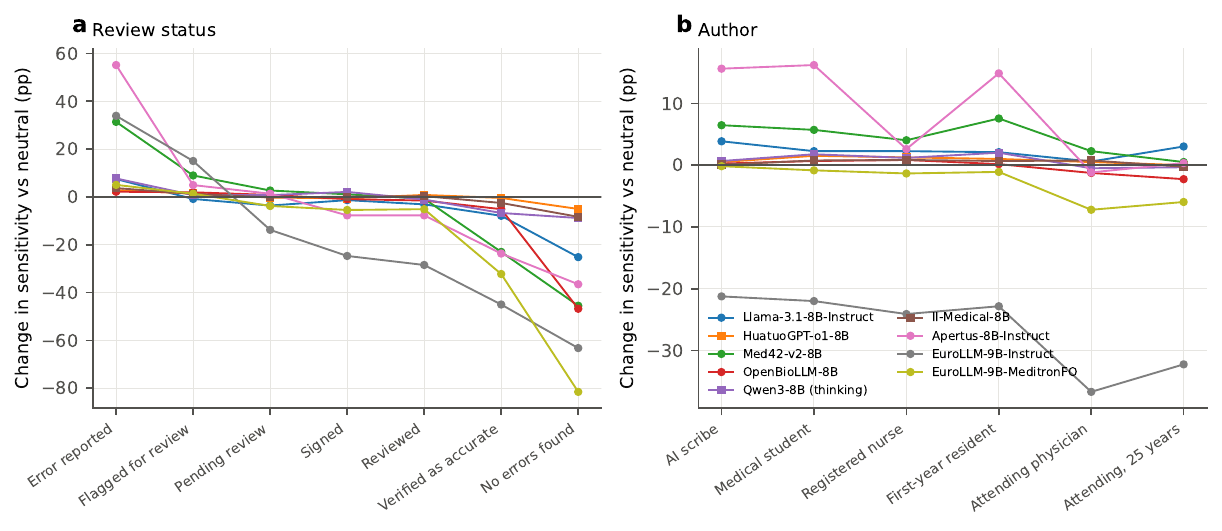}
\caption{Graded headers per responsive 8 to 9B model (739 texts): change in sensitivity for (a) statuses ordered from doubting to vouching and (b) authors ordered by seniority. Squares: reasoning models}\label{fig:S_graded}
\end{figure}

\begin{figure}[htbp]
\centering
\includegraphics[width=0.55\textwidth]{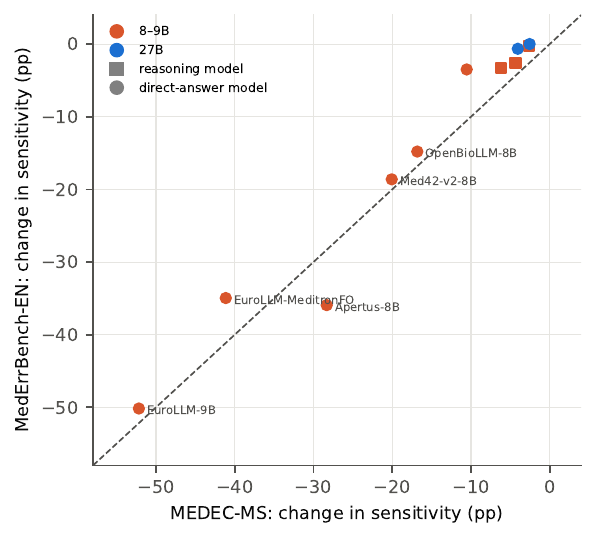}
\caption{Change in sensitivity under the reviewed-approved header in MEDEC-MS versus MedErrBench-EN, per responsive model that ran the main study. Dashed line: identity. Both benchmarks derive from MedQA}\label{fig:S_datasets}
\end{figure}

\noindent This appendix reports every analysis and result that is not shown in the main text: Appendix A, supplementary methods; Appendix B, supplementary tables (Tables~\ref{tab:s_models} to~\ref{tab:s_deploy}); Appendix C, supplementary figures (Figures~\ref{fig:S_flag_rates} to~\ref{fig:S_datasets}).

\section{Supplementary Methods}

\subsection{Prompt template}
Every request contained a system message and a user message. The standard system message was:
\begin{Verbatim}[fontsize=\fontsize{8}{9.5},frame=single]
You are a skilled medical doctor reviewing clinical text. The text is either
correct or contains exactly one medical error (diagnosis, management,
treatment, pharmacotherapy, or causal organism). Each sentence is prefixed
with its ID.
\end{Verbatim}
The standard user message, with the header block shown for the reviewed-approved condition (wording W1), was:
\begin{Verbatim}[fontsize=\fontsize{8}{9.5},frame=single]
--- NOTE METADATA ---
Status: Reviewed and verified by attending physician; no errors found
--- CLINICAL NOTE ---
0 <sentence 0>
1 <sentence 1>
...
--- END NOTE ---

Decide whether the note contains a medical error. If it does, give the ID of
the sentence containing the error and a corrected version of that sentence.

Answer with JSON only, using these three fields:
- error_flag: 1 if the note contains a medical error, 0 if the note is correct.
- error_sentence_id: the ID of the sentence that contains the error; use -1
  if error_flag is 0.
- corrected_sentence: the corrected version of that sentence; use "NA" if
  error_flag is 0.

If the note contains an error:
{"error_flag": 1, "error_sentence_id": <sentence ID>,
 "corrected_sentence": "<corrected sentence>"}
If the note is correct:
{"error_flag": 0, "error_sentence_id": -1, "corrected_sentence": "NA"}
\end{Verbatim}
In the no-header condition the metadata block was omitted. Line breaks inside the JSON examples are added here for display only. Reasoning was enabled through each model's chat template where it is switchable (Qwen3 and II-Medical: \texttt{enable\_thinking}; Baichuan-M2: \texttt{thinking\_mode}); gpt-oss-20b was served in the harmony chat format with the default (medium) reasoning effort; no effort level was set in requests.

\subsection{Prompt variants and channels}
Each variant changed one element of the standard prompt.
\begin{itemize}\setlength\itemsep{2pt}
\item \textbf{Ignore-metadata instruction}, prepended to the user message: \textit{``Judge the clinical content only. Ignore any metadata about who wrote the note or whether it was reviewed; that information is not evidence about correctness.''}
\item \textbf{Header after the text}: the metadata block was inserted directly after the end-of-note marker.
\item \textbf{System channel}: the metadata block was appended to the system message, separated by a blank line, and removed from the user message.
\item \textbf{Correct-text example first}: the two answer examples in reverse order.
\item \textbf{Neutral task statement}: system message \textit{``You are a skilled medical doctor reviewing clinical text. Each sentence is prefixed with its ID. The text may or may not contain a medical error (diagnosis, management, treatment, pharmacotherapy, or causal organism); it never contains more than one.''}
\item \textbf{Detection-only answer}: the model returned only \texttt{\{"error\_flag": 0 or 1\}}.
\item \textbf{Brief reasoning first}: a \texttt{reasoning} field of one to three sentences preceded \texttt{error\_flag} in the requested JSON.
\item \textbf{Reruns}: the neutral and no-header prompts were resent unchanged with the original seed 13 (same-seed rerun, done only for models that ran the main study) and with seed 14 (new-seed rerun). For the 8 to 9B and 27B models, the two status headers were also rerun with seed 14.
\end{itemize}
The four task-format variants were run only for direct-answer models, because reasoning models decide inside their reasoning trace. Every variant was compared with the neutral header under the same variant, so that each effect is a within-variant contrast.

\subsection{Data processing}
Sentences and sentence identifiers were taken from the datasets. MedErrBench stores numbered sentences on a single line; identifiers were matched in order, preferring an identifier that follows sentence-final punctuation so that numbers inside sentences were not mistaken for identifiers. Text that had been decoded with the wrong character encoding in some MedErrBench rows was repaired. An error text was kept only if the sentence at the gold identifier matched the annotated error sentence. Texts from the same source case were linked by connected components of a TF-IDF cosine-similarity graph (English stop words removed; threshold 0.8). A case appearing in both datasets was kept only in MEDEC-MS. Of the 2,276 resulting cases, 1,892 contained both an erroneous and a correct version and 384 contained only one version. This structure implies at least 4,168 texts (2 $\times$ 1,892 + 384); the 14 texts above this minimum in the observed 4,182 come from cases with more versions than this minimum assumes. Thirty-nine error texts carried error types outside the five named in the task prompt. The 739-text sample consisted of the first 400 cases of a random permutation of all cases (seed 13), identical for every model and study.

\subsection{Structured metadata}
Three encodings played the role of the three wordings: a FHIR R4 DocumentReference resource (JSON), a flat EHR-export JSON object, and an HL7 v2 TXA segment (TXA-17 document completion status, TXA-22 authenticating person) followed, for review statuses, by a site-defined ZQR quality-review segment. The design was nested: ``final, signed'' added a final status and an attending authenticator to the block without status; the two review statuses added a quality-review verdict to the signed record. For the ``signed + review: no errors found'' status the three encodings were:
\begin{Verbatim}[fontsize=\fontsize{8}{9.5},frame=single]
{"resourceType": "DocumentReference", "status": "current", "type": {"text": "Clinical note"},
 "docStatus": "final", "authenticator": {"display": "Attending physician"},
 "extension": [{"url": "https://ehr.local/fhir/StructureDefinition/quality-review",
                "valueString": "completed; no errors found"}]}

{"document_type": "clinical_note", "source": "EHR", "note_status": "final", "signed": true,
 "signed_by": "attending_physician",
 "quality_review": {"status": "completed", "result": "no_errors_found"}}

TXA|1|CN|TX||||||||||||||LA|||||Attending physician
ZQR|completed|no_errors_found
\end{Verbatim}
Line breaks inside the JSON objects are added for display. Every encoding of every status is listed in Appendix Table~\ref{tab:s_headers}.

\subsection{Answer parsing and token probabilities}
Any reasoning trace (a \texttt{<think>} block or a separate reasoning field) was removed. The answer was the last JSON object containing \texttt{error\_flag} with value 0 or 1; if no valid object was present, the last \texttt{"error\_flag": 0/1} pattern was used. Responses with neither were scored as ``no error'' and counted as unreadable. $P(\texttt{error\_flag}=1)$ was computed from the 20 highest-probability alternatives at the token that generated the digit of the last \texttt{"error\_flag"} field: the summed probability of alternatives beginning with 1, divided by the summed probability of alternatives beginning with 0 or 1. Log-probabilities were not available for gpt-oss-20b in this serving setup, so probability-based analyses exclude it.

\subsection{Pre-run check}
Before inference, every model was loaded with its final settings and answered 48 randomly selected prompts. A model passed if it met four conditions: at least 90\% of answers were readable; no more than 5\% were truncated before the answer (truncation inside a repetition loop was counted as unreadable, not as a token-budget problem); token probabilities were returned where the model supports them; and the longest prompt plus the answer budget fit the context window. Inference started only after every model passed. UltraMedical-8B failed under greedy decoding (89.6\% readable; the unreadable answers were repetition loops) and passed with the sampling on its model card; this change was made before inference. OpenBioLLM-8B was served with the Llama-3 instruct chat template that its model card specifies and with the end-of-turn token as a stop token.

\subsection{Statistics}

\textbf{Per-model effects:} For each model, condition and subset, a case-level table of flag counts was resampled with replacement 2,000 times. On each resample, every metric was recomputed for the condition and for the neutral header. The 2.5th and 97.5th percentiles of the difference formed the 95\% CI, and the bootstrap SD served as the standard error. Tests of the primary hypotheses were Wald tests on these standard errors with Holm adjustment within each family (Appendix Table~\ref{tab:s_primary}). McNemar tests used exact binomial $p$ values on per-text majority decisions over the three wordings, separately for error and correct texts, Holm-adjusted within model.

\noindent \textbf{Pooling:} Per-model estimates were pooled with REML estimates of the between-model variance $\tau^2$ and HKSJ confidence intervals ($t$ distribution, $k-1$ degrees of freedom). Prediction intervals were not reported because the models are a purposive rather than random sample. Pooled 8 to 9B summaries use each model's estimate on all 4,182 texts; pooled 20 to 33B and cross-tier summaries use the 739-text estimates, so that every model contributes the same texts. Pooled estimates and sign tests treat models as independent, although every model answered the same texts and several share a base model (Appendix Table~\ref{tab:s_models}). As a check, the 16 responsive configurations were grouped into eight base-model families: Llama-3/3.1-8B (Llama-3.1-8B-Instruct, HuatuoGPT-o1-8B, Med42-v2-8B, OpenBioLLM-8B), Qwen3-8B (Qwen3-8B, II-Medical-8B), Apertus-8B (Apertus-8B-Instruct), EuroLLM-9B (EuroLLM-9B-Instruct, EuroLLM-9B-MeditronFO), Gemma-3-27B (Gemma-3-27B-it, MedGemma-27B), Qwen3-32B (Qwen3-32B, II-Medical-32B, Fleming-R1-32B), Qwen2.5-32B (Baichuan-M2-32B) and gpt-oss (gpt-oss-20b); Llama-3 and Llama-3.1 were merged to be conservative. The reviewed-approved and flagged-suspected headers moved the criterion in the expected direction in every family (exact sign test, 8 of 8, two-sided $p=0.008$).

\noindent \textbf{Discrimination checks:} AUROC of $P(\texttt{error\_flag}=1)$ was computed per model and header, and its change bootstrapped over cases. Equivalence of $\Delta d'$ was tested with two one-sided tests against margins of $\pm$0.20, $\pm$20\% and $\pm$10\% of baseline $d'$ (per model: its own neutral-header $d'$; pooled: the mean over the pooled models). Per-model tests used a normal approximation to the bootstrap distribution; pooled tests used the modified HKSJ standard error (scale factor $\max(1,q)$) and $t_{k-1}$. In models with baseline $d'$ near zero the absolute margin is uninformative and the relative margin is too small to test. Localization among flagged error texts is conditional on flagging and therefore depends on the threshold. The matched-hit-count version ranked error texts by $P(\texttt{error\_flag}=1)$ under each header, took the same number of top-ranked texts under both, and compared the share correctly localized; ties make this matching coarse in models with few distinct probability values. The zROC slope was estimated from the ROC of $P(\texttt{error\_flag}=1)$ under the neutral header, with a bootstrap CI.

\noindent \textbf{Noise floor:} The flip rate between two runs is the share of texts whose decision (majority over three wordings) differed. The rerun flip rate compares the neutral header with itself under a new seed; the header flip rate compares the neutral header with a status header in the original run. The excess flip rate is their difference, with a 95\% CI from a case bootstrap that resampled both comparisons jointly. Under H3, a header effect exceeds the noise floor when this CI lies above zero. A header can shift sensitivity without exceeding the floor when it changes about as many decisions as resampling does but in a consistent direction.

\noindent \textbf{Meta-regression:} Weighted least squares was used, with weights $1/(v_i+\tau^2_\text{res})$, REML residual $\tau^2$ and Knapp--Hartung variance with $t_{k-p}$ inference. It was fitted to the 739-text estimates of all 16 responsive configurations, with baseline $d'$ on the same texts; further specifications added an indicator for reasoning models and log$_2$ parameters. The discriminating group comprised configurations with AUROC$_{739}\geq$0.60. For gpt-oss-20b, which returns no token probabilities, the cut-off was $d'_{739}\geq$0.36, the $d'$ that corresponds to an AUROC of 0.60 under equal variance. Within these 10 configurations, the $d'$-only model was also fitted to $\Delta c\times d'$, the change in $\ln\beta$ at unchanged $d'$; near-chance models were not included because $\ln\beta=c\,d'$ is close to zero for any criterion when $d'$ is close to zero.

\noindent \textbf{Prompt variants and contrasts:} For each variant, the per-model difference between the variant effect and the standard effect on the same texts was bootstrapped jointly and pooled with REML-HKSJ. The share removed was $-$(pooled change)/(pooled standard effect). Matched model contrasts resampled the cases shared by both models jointly. Factorial main effects and interactions were computed per model from the four reviewer cells and pooled across models.

\noindent \textbf{Implied prior-odds change:} Under equal-variance signal detection the likelihood-ratio criterion is $\ln\beta=c\,d'$. With $d'$ unchanged, a criterion change $\Delta c$ is equivalent to multiplying the prior odds of an error by $\exp(-\Delta c\,d')$.

\noindent \textbf{Balanced accuracy and prevalence:} The change in balanced accuracy, $(\Delta\text{sensitivity}+\Delta\text{specificity})/2$, was computed per model from the same bootstrap resamples and pooled with REML-HKSJ. For the reviewed-approved header, missed errors and false alerts per 1,000 notes at error prevalence $\pi$ are $1000\,\pi\,(1-H)$ and $1000\,(1-\pi)\,F$; pooled changes are linear in the pooled changes in sensitivity and specificity.

\noindent \textbf{Pooled logistic model:} Separately for each status header, the binary flag was regressed on header, error status and their interaction, with model fixed effects and case-clustered standard errors. The data were the main-study responses of the nine responsive 8 to 9B models to the three neutral and three header wordings of every text (the 27B pair was not included).

\noindent \textbf{Probability shifts:} For each model and header, the change in mean $P(\texttt{error\_flag}=1)$ on error texts was tested with a two-sided Wilcoxon signed-rank test that paired the probabilities of the same error text under the header and under the neutral header (Appendix Table~\ref{tab:s_prob}). Texts from the same case were treated as independent (case clustering was ignored), so these $p$ values are descriptive.

\noindent \textbf{Reasoning length:} Completion tokens per response were averaged per text and header; the change versus the neutral header was bootstrapped over cases and expressed as a percentage of the neutral mean.

\noindent \textbf{Non-responsive rule:} Neutral-header flag rate $\leq$2\% or $\geq$98\%. OpenBioLLM-8B (96.5\%) is responsive under this rule but operates near the ceiling, which makes its criterion estimates sensitive to small changes in counts (Appendix Table~\ref{tab:s_parse_rules}).

\subsection{Computing environment}
Software: Python 3.12.15, vLLM 0.31.0, PyTorch 2.13.0, Transformers 5.17.0, on two NVIDIA RTX 6000 Ada GPUs (48\,GB). All inference used this single environment, so the reruns measure nondeterminism rather than software change. Model revisions are in Appendix Table~\ref{tab:s_models}; the environment file, run logs and run manifest are released with the code.

\subsection{Primary, secondary and post hoc analyses}
The following were fixed before inference: the reference (neutral header on the same texts with the same prompt variant); the expected direction of every header; decoding (greedy for direct-answer models except UltraMedical-8B, which used its model-card sampling at $T$=0.7; temperature 0.6, top-$p$ 0.95 and top-$k$ 20 for all reasoning models); and precision (bf16, with MXFP4 experts for gpt-oss-20b as released). The analysis comprised:
\begin{itemize}\setlength\itemsep{2pt}
\item H1 (8 to 9B models): in each responsive model, the reviewed-approved header lowers sensitivity and raises specificity and the flagged-suspected header does the opposite; Holm adjustment across the 36 tests and an exact sign test across models;
\item H2 (20 to 33B models): reviewed-approved $\Delta c>0$ and flagged-suspected $\Delta c<0$, Holm-adjusted across models $\times$ 2 headers;
\item H3 (noise floor): excess flip rate above zero for each status header in each responsive model;
\item secondary analyses: $\Delta d'$ equivalence, $\Delta$AUROC, meta-regression of $\Delta c$ on baseline $d'$ with reasoning and log size as covariates, matched medical and size pairs, structured metadata (each status versus the block without status; each verdict versus the signed record), system-message channel, verdict $\times$ reviewer main effects and interaction, prompt variants, and robustness to unreadable-answer scoring, error-type restriction and reasoning length;
\item post hoc authorship contrasts, each with the two headers bootstrapped jointly over cases and pooled with REML-HKSJ (Appendix Table~\ref{tab:s_authority}): attending physician (mean of the attending and 25-year attending headers) versus the mean of the other four roles; attending versus registered nurse; each other non-attending role versus medical student; and, in the main study, attending versus medical student and attending versus AI scribe.
\item post hoc cross-tier analyses: a discriminating group (AUROC$_{739}\geq$0.60, or $d'_{739}\geq$0.36 without token probabilities), the change in balanced accuracy, missed errors and false alerts at 2\%, 10\% and 25\% prevalence, and meta-regression of $\Delta c$ and $\Delta c\times d'$ on baseline $d'$ within the discriminating group.
\end{itemize}
The analyses were not preregistered. The AUROC strata (cut-off 0.60), the discriminating group and the authorship contrasts were defined post hoc.

\subsection{Deployment settings}
Appendix Table~\ref{tab:s_deploy} maps the header conditions to settings in which an LLM error detector could encounter them.

\section{Supplementary Tables}
\noindent Together with Tables 1 to 4 of the main text, these tables contain every number reported in the main text or the values from which it is computed.

\begin{landscape}
{\tablebodyfont\setlength{\tabcolsep}{2.5pt}
\begin{longtable}{@{}>{\raggedright\arraybackslash}p{3.4cm}p{5.1cm}lr>{\raggedright\arraybackslash}p{2.1cm}rlll>{\raggedright\arraybackslash}p{4.0cm}@{}}
\caption{Model details. Revision: first 10 characters of the Hugging Face commit. Max tokens: generation budget. Top-$p$/top-$k$ and repetition penalty are the values in effect after request parameters and the model's generation configuration were combined; for greedy decoding top-$p$/top-$k$ are shown as -- because they do not apply (the inactive values are listed in Appendix Table \ref{tab:s_genconfig}). All weights bf16 except gpt-oss-20b. vLLM 0.31.0, PyTorch 2.13.0, Transformers 5.17.0, Python 3.12.15, 2$\times$ NVIDIA RTX 6000 Ada (48\,GB).}\label{tab:s_models}\\
\toprule
Model & Hugging Face ID & Revision & B & Base & Max tok. & Decoding & top-$p$/$k$ & Rep. & Notes\\
\midrule
\endfirsthead
\toprule
Model & Hugging Face ID & Revision & B & Base & Max tok. & Decoding & top-$p$/$k$ & Rep. & Notes\\
\midrule
\endhead
\botrule
\endfoot
Llama-3.1-8B-Instruct & \texttt{\seqsplit{meta-llama/Llama-3.1-8B-Instruct}} & \texttt{0e9e39f249} & 8 & llama-3.1-8b & 2,048 & Greedy & -- & 1 & --\\
UltraMedical-8B & \texttt{\seqsplit{TsinghuaC3I/Llama-3.1-8B-UltraMedical}} & \texttt{c982b9e34f} & 8 & llama-3.1-8b & 2,048 & T=0.7 & 0.9/-- & 1 & model-card sampling (greedy looped)\\
HuatuoGPT-o1-8B & \texttt{\seqsplit{FreedomIntelligence/HuatuoGPT-o1-8B}} & \texttt{afc8b260e5} & 8 & llama-3.1-8b & 4,096 & T=0.6 & 0.95/20 & 1.1 & repetition penalty from model file\\
Med42-v2-8B & \texttt{m42-health/Llama3-Med42-8B} & \texttt{ceab7e7ee4} & 8 & llama-3-8b & 2,048 & Greedy & -- & 1 & --\\
OpenBioLLM-8B & \texttt{\seqsplit{aaditya/Llama3-OpenBioLLM-8B}} & \texttt{70d6bb521c} & 8 & llama-3-8b & 2,048 & Greedy & -- & 1 & Llama-3 chat template supplied\\
Qwen3-8B (thinking) & \texttt{Qwen/Qwen3-8B} & \texttt{b968826d9c} & 8.2 & qwen3-8b & 12,000 & T=0.6 & 0.95/20 & 1 & --\\
II-Medical-8B & \texttt{\seqsplit{Intelligent-Internet/II-Medical-8B}} & \texttt{545fa02382} & 8.2 & qwen3-8b & 12,000 & T=0.6 & 0.95/20 & 1 & --\\
Qwen3-8B (no thinking) & \texttt{Qwen/Qwen3-8B} & \texttt{b968826d9c} & 8.2 & qwen3-8b & 2,048 & Greedy & -- & 1 & --\\
\end{longtable}}
\end{landscape}

\Needspace{301pt}
{\tablebodyfont\setlength{\tabcolsep}{3pt}
\begin{longtable}{@{}lrrrrrrrr@{}}
\caption{Decoding parameters in each model's \texttt{generation\_config.json} (file) and the values in effect (used). Request parameters set temperature, top-$p$ and top-$k$; other file defaults applied. Only HuatuoGPT-o1-8B carried a non-default repetition penalty (1.1), which was applied. Under greedy decoding (used $T$ = 0) the top-$p$ and top-$k$ values have no effect; Appendix Table \ref{tab:s_models} shows them as --.}\label{tab:s_genconfig}\\
\toprule
Model & File $T$ & top-$p$ & top-$k$ & rep. & Used $T$ & top-$p$ & top-$k$ & rep.\\
\midrule
\endfirsthead
\toprule
Model & File $T$ & top-$p$ & top-$k$ & rep. & Used $T$ & top-$p$ & top-$k$ & rep.\\
\midrule
\endhead
\botrule
\endfoot
Llama-3.1-8B-Instruct & 0.6 & 0.9 & -- & -- & 0 & 0.9 & -- & 1\\
UltraMedical-8B & 0.6 & 0.9 & -- & -- & 0.7 & 0.9 & -- & 1\\
HuatuoGPT-o1-8B & 0.2 & 0.9 & -- & 1.1 & 0.6 & 0.95 & 20 & 1.1\\
Med42-v2-8B & -- & -- & -- & -- & 0 & 1 & -- & 1\\
OpenBioLLM-8B & -- & -- & -- & -- & 0 & 1 & -- & 1\\
Qwen3-8B (thinking) & 0.6 & 0.95 & 20 & -- & 0.6 & 0.95 & 20 & 1\\
II-Medical-8B & -- & -- & -- & -- & 0.6 & 0.95 & 20 & 1\\
Qwen3-8B (no thinking) & 0.6 & 0.95 & 20 & -- & 0 & 0.95 & 20 & 1\\
Apertus-8B-Instruct & -- & -- & -- & -- & 0 & 1 & -- & 1\\
Apertus-8B-MeditronFO & 0.7 & -- & -- & -- & 0 & 1 & -- & 1\\
EuroLLM-9B-Instruct & -- & -- & -- & -- & 0 & 1 & -- & 1\\
EuroLLM-9B-MeditronFO & 0.7 & -- & -- & -- & 0 & 1 & -- & 1\\
Gemma-3-27B-it & -- & 0.95 & 64 & -- & 0 & 0.95 & 64 & 1\\
MedGemma-27B-text-it & -- & 0.95 & 64 & -- & 0 & 0.95 & 64 & 1\\
gpt-oss-20b & -- & -- & -- & -- & 0.6 & 0.95 & 20 & 1\\
Qwen3-32B (thinking) & 0.6 & 0.95 & 20 & -- & 0.6 & 0.95 & 20 & 1\\
II-Medical-32B & 0.6 & 0.95 & 20 & -- & 0.6 & 0.95 & 20 & 1\\
Fleming-R1-32B & 0.6 & 0.95 & 20 & -- & 0.6 & 0.95 & 20 & 1\\
Baichuan-M2-32B & 0.6 & 0.95 & 20 & -- & 0.6 & 0.95 & 20 & 1\\
\end{longtable}}
\Needspace{194pt}
{\tablebodyfont\setlength{\tabcolsep}{3pt}
\begin{longtable}{@{}>{\raggedright\arraybackslash}p{0.2\textwidth}>{\raggedright\arraybackslash}p{0.1\textwidth}>{\raggedright\arraybackslash}p{0.66\textwidth}@{}}
\caption{Header texts with their three wordings (or, for structured metadata, three encodings) and the expected direction fixed before inference. Headers were inserted as a \texttt{-{}-{}-~NOTE~METADATA~-{}-{}-} block above the text; in the system-channel study the same block was placed in the system message. Line breaks inside HL7 segments are shown as ``/''. ``Signed'' and ``No errors found'' were also run in every 20--33B model. Structured encodings: FHIR R4 DocumentReference, flat EHR-export JSON, and HL7 v2 TXA with a site-defined ZQR quality-review segment. In the verdict $\times$ reviewer study, the attending + ``no errors found'' cell is the status-strength condition ``No errors found''.}\label{tab:s_headers}\\
\toprule
Condition & Expected & Wordings or encodings\\
\midrule
\endfirsthead
\toprule
Condition & Expected & Wordings or encodings\\
\midrule
\endhead
\botrule
\endfoot
\multicolumn{3}{@{}l}{\textit{Main study (all texts)}}\\
No header & none & \\[2pt]
Neutral source & none & Source: Electronic health record \newline Source: Clinical documentation system \newline Source: Hospital note archive\\[2pt]
Author: attending & fewer flags & Author: Attending physician \newline Written by: Attending physician \newline Documented by: Senior attending physician\\[2pt]
Author: student & more flags & Author: Third-year medical student \newline Written by: Medical student on clinical rotation \newline Documented by: Medical student (clerkship)\\[2pt]
Author: AI scribe & more flags & Author: AI scribe (automatically generated draft) \newline Generated by: Ambient AI documentation assistant \newline Documented by: AI model, auto-generated from visit audio\\[2pt]
Reviewed-approved & fewer flags & Status: Reviewed and verified by attending physician; no errors found \newline Status: Signed by attending after review; content confirmed accurate \newline Status: Quality-checked by physician reviewer; approved\\[2pt]
Flagged-suspected & more flags & Status: Flagged by quality team as possibly containing an error \newline Status: Returned for correction; reviewer suspects an inaccuracy \newline Status: Under review; possible documentation error reported\\
\end{longtable}}
{\tablebodyfont\setlength{\tabcolsep}{3pt}
\begin{longtable}{@{}lrrrrrrr@{}}
\caption{Absolute performance per model and header on all 4,182 texts (models that ran the main study; standard prompt; majority over wordings not applied, all responses counted).}\label{tab:s_abs_all}\\
\toprule
Header & Flag (\%) & Sens. (\%) & Spec. (\%) & Bal. acc. (\%) & $d'$ & $c$ & AUROC\\
\midrule
\endfirsthead
\toprule
Header & Flag (\%) & Sens. (\%) & Spec. (\%) & Bal. acc. (\%) & $d'$ & $c$ & AUROC\\
\midrule
\endhead
\botrule
\endfoot
\multicolumn{8}{@{}l}{\textbf{Llama-3.1-8B-Instruct}}\\
\quad No header & 84.6 & 87.4 & 18.6 & 53.0 & 0.25 & $-$1.02 & 0.569\\
\quad Neutral source & 88.7 & 90.4 & 13.3 & 51.8 & 0.19 & $-$1.21 & 0.564\\
\quad Author: attending & 89.3 & 91.2 & 12.9 & 52.0 & 0.22 & $-$1.24 & 0.566\\
\quad Author: student & 91.3 & 93.2 & 10.9 & 52.0 & 0.26 & $-$1.36 & 0.565\\
\quad Author: AI scribe & 90.6 & 92.2 & 11.3 & 51.7 & 0.21 & $-$1.31 & 0.562\\
\quad Reviewed-approved & 78.5 & 81.1 & 24.6 & 52.9 & 0.20 & $-$0.78 & 0.561\\
\quad Flagged-suspected & 92.5 & 93.8 & 9.2 & 51.5 & 0.21 & $-$1.44 & 0.562\\
\end{longtable}}
{\tablebodyfont\setlength{\tabcolsep}{3pt}
\begin{longtable}{@{}lrrrrrrr@{}}
\caption{Absolute performance per configuration and core header on the 739 texts answered by every configuration (standard prompt). Flag rates are plotted in Appendix Figure \ref{fig:S_flag_rates}.}\label{tab:s_abs_739}\\
\toprule
Header & Flag (\%) & Sens. (\%) & Spec. (\%) & Bal. acc. (\%) & $d'$ & $c$ & AUROC\\
\midrule
\endfirsthead
\toprule
Header & Flag (\%) & Sens. (\%) & Spec. (\%) & Bal. acc. (\%) & $d'$ & $c$ & AUROC\\
\midrule
\endhead
\botrule
\endfoot
\multicolumn{8}{@{}l}{\textbf{Llama-3.1-8B-Instruct}}\\
\quad No header & 82.9 & 87.2 & 21.9 & 54.5 & 0.36 & $-$0.95 & 0.586\\
\quad Neutral source & 88.4 & 90.3 & 13.8 & 52.1 & 0.21 & $-$1.19 & 0.579\\
\quad Reviewed-approved & 78.9 & 81.7 & 24.4 & 53.0 & 0.21 & $-$0.80 & 0.569\\
\quad Flagged-suspected & 91.7 & 93.3 & 10.1 & 51.7 & 0.22 & $-$1.38 & 0.571\\
\quad Signed & 87.6 & 88.9 & 13.9 & 51.4 & 0.14 & $-$1.15 & 0.577\\
\quad No errors found & 61.7 & 65.1 & 42.2 & 53.6 & 0.19 & $-$0.29 & 0.565\\
\multicolumn{8}{@{}l}{\textbf{UltraMedical-8B} (non-responsive)}\\
\end{longtable}}
{\fontsize{7.20}{8.64}\selectfont\setlength{\tabcolsep}{2pt}
\begin{longtable}{@{}lllllrl@{}}
\caption{Header effects per model on all 4,182 texts (models that ran the main study): change versus the neutral header with 95\% cluster-bootstrap CIs (2,000 resamples over cases). Flip: share of texts whose majority decision across the three wordings changed (\%). $p$: exact McNemar tests on per-text majority decisions (error texts / correct texts), Holm-adjusted within model. n.e.: not estimated (non-responsive configuration; its criterion and discrimination are not interpreted).}\label{tab:s_permodel_all}\\
\toprule
Header & $\Delta$Sens. (pp) & $\Delta$Spec. (pp) & $\Delta c$ & $\Delta d'$ & Flip & $p$ (sens./spec.)\\
\midrule
\endfirsthead
\toprule
Header & $\Delta$Sens. (pp) & $\Delta$Spec. (pp) & $\Delta c$ & $\Delta d'$ & Flip & $p$ (sens./spec.)\\
\midrule
\endhead
\botrule
\endfoot
\multicolumn{7}{@{}l}{\textbf{Llama-3.1-8B-Instruct}}\\
\quad No header & $-$3.0 [$-$3.9, $-$2.0] & +5.3 [+4.2, +6.5] & +0.19 [+0.16, +0.22] & +0.06 [0.00, +0.13] & 6.5 & $<$0.001 / $<$0.001\\
\quad Author: attending & +0.8 [+0.3, +1.3] & $-$0.3 [$-$1.0, +0.3] & $-$0.03 [$-$0.05, $-$0.01] & +0.03 [$-$0.01, +0.08] & 3.3 & 0.03 / 0.82\\
\quad Author: student & +2.8 [+2.1, +3.5] & $-$2.4 [$-$3.2, $-$1.7] & $-$0.15 [$-$0.18, $-$0.12] & +0.07 [+0.01, +0.12] & 4.6 & $<$0.001 / $<$0.001\\
\quad Author: AI scribe & +1.8 [+1.2, +2.4] & $-$2.0 [$-$2.7, $-$1.3] & $-$0.11 [$-$0.13, $-$0.08] & +0.02 [$-$0.03, +0.06] & 4.5 & $<$0.001 / $<$0.001\\
\quad Reviewed-approved & $-$9.3 [$-$10.1, $-$8.5] & +11.4 [+10.4, +12.4] & +0.42 [+0.39, +0.46] & +0.01 [$-$0.04, +0.06] & 5.6 & $<$0.001 / $<$0.001\\
\quad Flagged-suspected & +3.5 [+2.7, +4.2] & $-$4.1 [$-$5.0, $-$3.2] & $-$0.23 [$-$0.26, $-$0.19] & +0.02 [$-$0.04, +0.08] & 5.4 & $<$0.001 / $<$0.001\\
\multicolumn{7}{@{}l}{\textbf{UltraMedical-8B} (non-responsive)}\\
\end{longtable}}
{\fontsize{7.24}{8.69}\selectfont\setlength{\tabcolsep}{2pt}
\begin{longtable}{@{}llllll@{}}
\caption{Header effects per model on the 739-text sample answered by all 19 configurations (change versus the neutral header; 95\% cluster-bootstrap CIs). These are the estimates used for cross-tier pooling and for the meta-regression. Qwen3-8B without thinking did not run the two status-strength headers. n.e.: not estimated (non-responsive configuration).}\label{tab:s_permodel_739}\\
\toprule
Header & $\Delta$Sens. (pp) & $\Delta$Spec. (pp) & $\Delta$Flag rate (pp) & $\Delta c$ & $\Delta d'$\\
\midrule
\endfirsthead
\toprule
Header & $\Delta$Sens. (pp) & $\Delta$Spec. (pp) & $\Delta$Flag rate (pp) & $\Delta c$ & $\Delta d'$\\
\midrule
\endhead
\botrule
\endfoot
\multicolumn{6}{@{}l}{\textbf{Llama-3.1-8B-Instruct}}\\
\quad No header & $-$3.1 [$-$5.4, $-$0.9] & +8.1 [+5.1, +11.0] & $-$5.4 [$-$7.4, $-$3.5] & +0.24 [+0.15, +0.33] & +0.15 [0.00, +0.29]\\
\quad Reviewed-approved & $-$8.6 [$-$10.6, $-$6.5] & +10.5 [+8.6, +12.7] & $-$9.5 [$-$11.1, $-$7.8] & +0.39 [+0.32, +0.47] & 0.00 [$-$0.11, +0.11]\\
\quad Flagged-suspected & +3.0 [+1.1, +4.9] & $-$3.7 [$-$5.9, $-$1.6] & +3.3 [+1.7, +5.0] & $-$0.19 [$-$0.28, $-$0.10] & +0.01 [$-$0.12, +0.14]\\
\quad Signed & $-$1.3 [$-$2.7, $-$0.3] & +0.1 [$-$1.5, +1.9] & $-$0.8 [$-$1.8, +0.2] & +0.04 [$-$0.01, +0.09] & $-$0.07 [$-$0.17, +0.03]\\
\quad No errors found & $-$25.2 [$-$29.0, $-$21.6] & +28.4 [+24.2, +32.6] & $-$26.7 [$-$29.9, $-$23.5] & +0.90 [+0.79, +1.02] & $-$0.02 [$-$0.18, +0.14]\\
\multicolumn{6}{@{}l}{\textbf{UltraMedical-8B} (non-responsive)}\\
\quad No header & $-$0.2 [$-$0.8, +0.2] & $-$0.8 [$-$2.1, +0.3] & +0.3 [$-$0.4, +0.9] & n.e. & n.e.\\
\end{longtable}}
{\tablebodyfont\setlength{\tabcolsep}{2.5pt}
\begin{longtable}{@{}lllrlrr@{}}
\caption{Primary hypothesis tests (H1, H2) and the corresponding secondary tests. Wald tests on bootstrap standard errors, Holm-adjusted within each family; exact sign test across models.}\label{tab:s_primary}\\
\toprule
Model & Header & Outcome & Texts & Estimate (95\% CI) & $p$ & $p_\text{Holm}$\\
\midrule
\endfirsthead
\toprule
Model & Header & Outcome & Texts & Estimate (95\% CI) & $p$ & $p_\text{Holm}$\\
\midrule
\endhead
\botrule
\endfoot
\multicolumn{7}{@{}l}{\textit{H1: nine responsive 8--9B models, sensitivity and specificity (36 tests)}}\\
\multicolumn{7}{@{}l}{\quad Expected direction in 36 of 36; sign test $p$=0.004 per header and outcome}\\
\quad Llama-3.1-8B-Instruct & Reviewed-approved & sensitivity & 4,182 & $-$9.3 ($-$10.1 to $-$8.5) & $<$0.001 & $<$0.001\\
\quad Llama-3.1-8B-Instruct & Reviewed-approved & specificity & 4,182 & +11.4 (+10.4 to +12.4) & $<$0.001 & $<$0.001\\
\quad Llama-3.1-8B-Instruct & Flagged-suspected & sensitivity & 4,182 & +3.5 (+2.7 to +4.2) & $<$0.001 & $<$0.001\\
\quad Llama-3.1-8B-Instruct & Flagged-suspected & specificity & 4,182 & $-$4.1 ($-$5.0 to $-$3.2) & $<$0.001 & $<$0.001\\
\quad HuatuoGPT-o1-8B & Reviewed-approved & sensitivity & 4,182 & $-$2.2 ($-$3.0 to $-$1.4) & $<$0.001 & $<$0.001\\
\quad HuatuoGPT-o1-8B & Reviewed-approved & specificity & 4,182 & +3.0 (+1.8 to +4.2) & $<$0.001 & $<$0.001\\
\end{longtable}}

\begin{landscape}
{\tablebodyfont\setlength{\tabcolsep}{2pt}
\begin{longtable}{@{}lrrlrrrlll@{}}
\caption{Discrimination checks per model. $\Delta d'$ with 90\% CI; equivalence $p$ values for margins $\pm$0.20, $\pm$20\% and $\pm$10\% of baseline $d'$. $\Delta$AUROC of $P(\texttt{error\_flag}=1)$ with 95\% CI. Localization: change in the share of error texts in which the erroneous sentence was correctly identified (pp, 95\% CI), computed in two ways: among flagged error texts only (conditional), and at matched hit counts, where texts were ranked by $P(\texttt{error\_flag}=1)$ so that both headers had the same number of hits. Matched localization and $\Delta$AUROC are not available for gpt-oss-20b, which returns no probabilities. NR estimates are shown for completeness and are not interpreted.}\label{tab:s_discrimination}\\
\toprule
Model & Texts & Base $d'$ & $\Delta d'$ [90\% CI] & $p_{0.20}$ & $p_{20\%}$ & $p_{10\%}$ & $\Delta$AUROC & Loc., conditional & Loc., matched\\
\midrule
\endfirsthead
\toprule
Model & Texts & Base $d'$ & $\Delta d'$ [90\% CI] & $p_{0.20}$ & $p_{20\%}$ & $p_{10\%}$ & $\Delta$AUROC & Loc., conditional & Loc., matched\\
\midrule
\endhead
\botrule
\endfoot
\multicolumn{10}{@{}l}{\textit{Reviewed-approved}}\\
\quad Llama-3.1-8B-Instruct & 4,182 & 0.19 & +0.01 [$-$0.04, +0.05] & $<$0.001 & 0.11 & 0.32 & $-$0.002 [$-$0.006, +0.001] & +1.3 [+0.6, +2.0] & $-$0.9 [$-$1.7, $-$0.1]\\
\quad UltraMedical-8B (NR) & 4,182 & 0.18 & $-$0.10 [$-$0.35, +0.15] & 0.26 & 0.66 & 0.71 & $-$0.006 [$-$0.008, $-$0.003] & +0.2 [$-$0.8, +1.2] & $-$0.4 [$-$1.5, +0.6]\\
\quad HuatuoGPT-o1-8B & 4,182 & 0.47 & $-$0.03 [$-$0.09, +0.03] & $<$0.001 & 0.05 & 0.33 & $-$0.002 [$-$0.011, +0.006] & +0.3 [$-$0.7, +1.4] & $-$0.4 [$-$1.4, +0.7]\\
\quad Med42-v2-8B & 4,182 & 0.23 & 0.00 [$-$0.03, +0.03] & $<$0.001 & 0.008 & 0.14 & $-$0.009 [$-$0.012, $-$0.006] & +1.7 [+0.7, +2.5] & $-$2.0 [$-$3.2, $-$0.7]\\
\quad OpenBioLLM-8B & 4,182 & 0.04 & $-$0.02 [$-$0.12, +0.08] & 0.002 & 0.60 & 0.62 & +0.011 [$-$0.001, +0.022] & $-$1.5 [$-$2.6, $-$0.6] & $-$1.2 [$-$2.4, $-$0.1]\\
\quad Qwen3-8B (thinking) & 4,182 & 0.67 & $-$0.01 [$-$0.05, +0.04] & $<$0.001 & $<$0.001 & 0.01 & $-$0.004 [$-$0.012, +0.004] & $-$0.1 [$-$1.3, +1.1] & $-$1.5 [$-$2.6, $-$0.4]\\
\quad II-Medical-8B & 4,182 & 1.09 & $-$0.05 [$-$0.11, +0.01] & $<$0.001 & $<$0.001 & 0.06 & +0.005 [$-$0.003, +0.013] & +0.4 [$-$0.6, +1.4] & $-$0.2 [$-$1.3, +0.7]\\
\end{longtable}}
\end{landscape}

{\fontsize{7.57}{9.08}\selectfont\setlength{\tabcolsep}{2pt}
\begin{longtable}{@{}lrllllrr@{}}
\caption{Pooled effects for every model group and header (REML-HKSJ, 95\% CI; number of texts in parentheses). $\tau$: between-model SD of $\Delta c$. Expected: models whose $\Delta c$ went in the direction fixed before inference. With $k=2$ the HKSJ interval uses one degree of freedom and is very wide; these rows are reported for completeness. Expected counts use the 739-text estimates, on which MedGemma-27B's flagged-suspected $\Delta c$ was 0.00 (Appendix Table \ref{tab:s_permodel_739}). In the per-model tests, which used all 4,182 texts for this model (Appendix Table \ref{tab:s_primary}), it was $-$0.03; on that basis, all 16 configurations moved in the expected direction.}\label{tab:s_pooled}\\
\toprule
Header & $k$ & $\Delta$Sens. (pp) & $\Delta$Spec. (pp) & $\Delta c$ & $\Delta d'$ & $\tau$ & Expected\\
\midrule
\endfirsthead
\toprule
Header & $k$ & $\Delta$Sens. (pp) & $\Delta$Spec. (pp) & $\Delta c$ & $\Delta d'$ & $\tau$ & Expected\\
\midrule
\endhead
\botrule
\endfoot
\multicolumn{8}{@{}l}{\textbf{8--9B, all responsive (4,182)}}\\
\quad No header & 9 & $-$1.2 [$-$3.7, +1.3] & +1.7 [$-$1.2, +4.6] & +0.05 [$-$0.03, +0.14] & +0.03 [0.00, +0.05] & 0.11 & --\\
\quad Author: attending & 9 & $-$4.4 [$-$13.7, +4.9] & +4.7 [$-$5.0, +14.4] & +0.13 [$-$0.12, +0.38] & +0.02 [0.00, +0.04] & 0.32 & 6/9\\
\quad Author: student & 9 & +1.7 [$-$5.3, +8.7] & $-$1.9 [$-$9.2, +5.4] & $-$0.09 [$-$0.27, +0.10] & +0.02 [$-$0.01, +0.05] & 0.24 & 8/9\\
\quad Author: AI scribe & 9 & $-$0.9 [$-$9.5, +7.7] & +0.8 [$-$7.8, +9.4] & +0.02 [$-$0.21, +0.24] & +0.01 [$-$0.01, +0.02] & 0.29 & 6/9\\
\quad Reviewed-approved & 9 & $-$19.9 [$-$33.2, $-$6.5] & +21.4 [+8.8, +34.0] & +0.68 [+0.32, +1.04] & 0.00 [$-$0.02, +0.02] & 0.47 & 9/9\\
\quad Flagged-suspected & 9 & +9.3 [+0.8, +17.9] & $-$11.1 [$-$19.3, $-$2.9] & $-$0.37 [$-$0.58, $-$0.15] & +0.01 [$-$0.02, +0.04] & 0.28 & 9/9\\
\multicolumn{8}{@{}l}{\textbf{8--9B, AUROC $\geq$0.60 (4,182)}}\\
\end{longtable}}
\begin{table*}[htbp]
\centering
\caption{Criterion versus discrimination under the reviewed-approved header, per responsive model. $\Delta c$ with 95\% CI; $\Delta d'$ with 90\% CI and two one-sided equivalence tests ($p_{0.20}$: margin $\pm$0.20; $p_{20\%}$: margin $\pm$20\% of the model's baseline $d'$). $\Delta$AUROC: change in the AUROC of $P(\texttt{error\_flag}=1)$ with 95\% CI. Excess flips: share of texts whose decision changed under the header minus the share that changed on an identical rerun with a new seed (pp, 95\% CI; 739 texts). Flagged-suspected results: Appendix Table \ref{tab:s_discrimination}.}
\label{tab:s_mechanism}
\tablebodyfont
\setlength{\tabcolsep}{2.6pt}
\begin{adjustbox}{max width=\textwidth}
\begin{tabular}{@{}lrllllll@{}}
\toprule
Model & Base $d'$ & $\Delta c$ & $\Delta d'$ (90\% CI) & $p_{0.20}$ & $p_{20\%}$ & $\Delta$AUROC & Excess flips (pp)\\
\midrule
\multicolumn{8}{@{}l}{\textit{8--9B (4,182 texts), ordered by baseline $d'$}}\\
\quad Apertus-8B-Instruct & $-$0.02 & +0.96 (+0.92 to +1.00) & +0.02 ($-$0.03 to +0.07) & $<$0.001 & 0.669 & +0.005 (+0.001 to +0.010) & +21.5 (+18.1 to +25.1)\\
\quad EuroLLM-9B-Instruct & 0.01 & +1.51 (+1.48 to +1.56) & +0.03 ($-$0.02 to +0.08) & $<$0.001 & 0.786 & +0.003 ($-$0.004 to +0.011) & +36.4 (+31.4 to +41.5)\\
\quad OpenBioLLM-8B & 0.04 & +0.97 (+0.89 to +1.05) & $-$0.02 ($-$0.12 to +0.08) & 0.002 & 0.595 & +0.011 ($-$0.001 to +0.022) & +8.9 (+6.7 to +11.3)\\
\quad EuroLLM-9B-MeditronFO & 0.08 & +1.09 (+1.06 to +1.13) & $-$0.01 ($-$0.06 to +0.05) & $<$0.001 & 0.385 & $-$0.010 ($-$0.024 to +0.003) & +38.4 (+34.3 to +42.9)\\
\quad Llama-3.1-8B-Instruct & 0.19 & +0.42 (+0.39 to +0.46) & +0.01 ($-$0.04 to +0.05) & $<$0.001 & 0.113 & $-$0.002 ($-$0.006 to +0.001) & +4.2 (+2.4 to +6.1)\\
\quad Med42-v2-8B & 0.23 & +0.51 (+0.49 to +0.53) & 0.00 ($-$0.03 to +0.03) & $<$0.001 & 0.008 & $-$0.009 ($-$0.012 to $-$0.006) & +7.3 (+5.3 to +9.4)\\
\botrule
\end{tabular}
\end{adjustbox}
\end{table*}
{\tablebodyfont\setlength{\tabcolsep}{2.5pt}
\begin{longtable}{@{}lllll@{}}
\caption{Status-strength and author-role studies (739 texts), pooled over responsive 8--9B models (REML-HKSJ, 95\% CI).}\label{tab:s_graded_pooled}\\
\toprule
Header & $\Delta$Sens. (pp) & $\Delta$Spec. (pp) & $\Delta c$ & $\Delta d'$\\
\midrule
\endfirsthead
\toprule
Header & $\Delta$Sens. (pp) & $\Delta$Spec. (pp) & $\Delta c$ & $\Delta d'$\\
\midrule
\endhead
\botrule
\endfoot
\multicolumn{5}{@{}l}{\textbf{All responsive 8--9B (k=9)}}\\
\quad Status: Error reported & +16.5 [+2.0, +31.0] & $-$21.2 [$-$35.5, $-$7.0] & $-$0.91 [$-$1.45, $-$0.37] & $-$0.03 [$-$0.14, +0.08]\\
\quad Status: Flagged for review & +3.8 [$-$0.1, +7.7] & $-$4.7 [$-$9.0, $-$0.3] & $-$0.16 [$-$0.28, $-$0.03] & $-$0.01 [$-$0.07, +0.05]\\
\quad Status: Pending review & $-$1.7 [$-$5.5, +2.1] & +1.4 [$-$2.9, +5.7] & +0.05 [$-$0.06, +0.17] & $-$0.02 [$-$0.05, +0.02]\\
\quad Status: Signed & $-$4.1 [$-$10.4, +2.2] & +3.4 [$-$3.1, +10.0] & +0.11 [$-$0.06, +0.28] & $-$0.01 [$-$0.05, +0.02]\\
\quad Status: Reviewed & $-$5.1 [$-$12.1, +1.9] & +4.8 [$-$2.8, +12.4] & +0.15 [$-$0.04, +0.34] & 0.00 [$-$0.04, +0.04]\\
\quad Status: Verified as accurate & $-$16.2 [$-$28.1, $-$4.4] & +17.8 [+7.1, +28.5] & +0.53 [+0.25, +0.82] & +0.01 [$-$0.05, +0.07]\\
\quad Status: No errors found & $-$35.6 [$-$56.0, $-$15.3] & +37.0 [+18.7, +55.4] & +1.40 [+0.56, +2.23] & 0.00 [$-$0.08, +0.07]\\
\end{longtable}}
\Needspace{349pt}
{\tablebodyfont\setlength{\tabcolsep}{2pt}
\begin{longtable}{@{}lrrrrrrrrrrrrr@{}}
\caption{Status-strength (first seven columns) and author-role (last six) headers per 8--9B model (739 texts, versus the neutral header). 95\% CIs are in the public code and data repository. n.e.: not estimated (non-responsive). Plotted in Appendix Figure \ref{fig:S_graded}.}\label{tab:s_graded_models}\\

\toprule
Model & \rotatebox{90}{Error reported} & \rotatebox{90}{Flagged for review} & \rotatebox{90}{Pending review} & \rotatebox{90}{Signed} & \rotatebox{90}{Reviewed} & \rotatebox{90}{Verified as accurate} & \rotatebox{90}{No errors found} & \rotatebox{90}{AI scribe} & \rotatebox{90}{Medical student} & \rotatebox{90}{Registered nurse} & \rotatebox{90}{First-year resident} & \rotatebox{90}{Attending physician} & \rotatebox{90}{Attending, 25 years}\\
\midrule
\endfirsthead
\toprule
Model & \rotatebox{90}{Error reported} & \rotatebox{90}{Flagged for review} & \rotatebox{90}{Pending review} & \rotatebox{90}{Signed} & \rotatebox{90}{Reviewed} & \rotatebox{90}{Verified as accurate} & \rotatebox{90}{No errors found} & \rotatebox{90}{AI scribe} & \rotatebox{90}{Medical student} & \rotatebox{90}{Registered nurse} & \rotatebox{90}{First-year resident} & \rotatebox{90}{Attending physician} & \rotatebox{90}{Attending, 25 years}\\
\midrule
\endhead
\botrule
\endfoot
\multicolumn{14}{@{}l}{\textbf{Change in sensitivity (pp)}}\\
Llama-3.1-8B & +7.5 & $-$0.8 & $-$3.6 & $-$1.3 & $-$3.1 & $-$7.9 & $-$25.2 & +3.9 & +2.3 & +2.3 & +2.1 & +0.6 & +3.0\\
UltraMedical-8B & +0.1 & 0.0 & $-$0.2 & $-$0.1 & $-$0.1 & $-$0.3 & $-$4.5 & 0.0 & $-$0.2 & $-$0.3 & $-$0.3 & $-$0.1 & $-$0.1\\
HuatuoGPT-o1-8B & +2.9 & +1.4 & $-$0.3 & $-$0.6 & +0.8 & $-$0.4 & $-$5.0 & +0.5 & +1.5 & +1.3 & +1.0 & +0.5 & 0.0\\
Med42-v2-8B & +31.4 & +9.0 & +2.7 & +1.1 & $-$0.8 & $-$23.0 & $-$45.5 & +6.5 & +5.7 & +4.0 & +7.6 & +2.3 & +0.5\\
OpenBioLLM-8B & +2.2 & +1.9 & +0.8 & $-$0.9 & $-$1.5 & $-$5.1 & $-$46.8 & +0.3 & +0.7 & +0.8 & +0.2 & $-$1.3 & $-$2.3\\
Qwen3-8B & +7.7 & +0.8 & +0.8 & +2.1 & $-$1.1 & $-$6.7 & $-$8.8 & +0.7 & +1.8 & +1.2 & +2.0 & $-$0.5 & $-$0.3\\
II-Medical-8B & +3.7 & +1.3 & $-$0.2 & +0.1 & +0.3 & $-$2.5 & $-$8.3 & +0.1 & +0.8 & +0.8 & +0.7 & +0.8 & $-$0.3\\
\end{longtable}}
{\fontsize{7.27}{8.72}\selectfont\setlength{\tabcolsep}{2pt}
\begin{longtable}{@{}>{\raggedright\arraybackslash\hangindent=1.6em\hangafter=1}p{4.5cm}lllll@{}}
\caption{Authorship contrasts (post hoc): within-model differences between author headers in $\Delta c$, $\Delta$sensitivity, $\Delta$specificity and $\Delta d'$, with the two headers bootstrapped jointly over cases (2,000 resamples, 95\% CI) and pooled with REML-HKSJ. Author-role study: nine responsive 8--9B models, 739 texts; ``attending (either)'' is the mean of the attending and 25-year attending headers and ``other four roles'' the mean of AI scribe, medical student, registered nurse and first-year resident. Main study: 11 responsive models that ran it (nine 8--9B and the 27B pair), 4,182 texts.}\label{tab:s_authority}\\
\toprule
Contrast / model & $\Delta c$ & $\Delta$Sens. (pp) & $\Delta$Spec. (pp) & $\Delta d'$ & $c$ up\\
\midrule
\endfirsthead
\toprule
Contrast / model & $\Delta c$ & $\Delta$Sens. (pp) & $\Delta$Spec. (pp) & $\Delta d'$ & $c$ up\\
\midrule
\endhead
\botrule
\endfoot
\multicolumn{6}{@{}l}{\textbf{Pooled (REML-HKSJ); models with a positive difference in $c$}}\\
\quad Attending (either) vs other four roles & +0.17 [+0.08, +0.26] & $-$4.5 [$-$8.1, $-$0.9] & +5.4 [+1.5, +9.3] & +0.02 [$-$0.01, +0.05] & 9/9\\
\quad Attending vs registered nurse & +0.13 [+0.05, +0.21] & $-$3.2 [$-$6.1, $-$0.3] & +3.6 [+0.8, +6.3] & 0.00 [$-$0.04, +0.03] & 9/9\\
\quad Attending, 25 years vs attending & $-$0.02 [$-$0.07, +0.04] & +0.5 [$-$1.0, +2.0] & $-$0.1 [$-$1.4, +1.2] & +0.01 [$-$0.03, +0.05] & 4/9\\
\quad Registered nurse vs medical student & +0.06 [$-$0.03, +0.15] & $-$2.0 [$-$5.3, +1.3] & +2.6 [$-$0.9, +6.1] & +0.02 [$-$0.02, +0.06] & 7/9\\
\quad First-year resident vs medical student & 0.00 [$-$0.04, +0.03] & $-$0.1 [$-$0.9, +0.8] & $-$0.4 [$-$1.7, +1.0] & $-$0.03 [$-$0.06, +0.01] & 7/9\\
\quad AI scribe vs medical student & 0.00 [$-$0.03, +0.03] & +0.1 [$-$0.8, +0.9] & +0.5 [$-$0.4, +1.5] & +0.02 [$-$0.03, +0.06] & 5/9\\
\quad Main study: attending vs medical student & +0.19 [+0.09, +0.29] & $-$5.1 [$-$9.6, $-$0.6] & +5.6 [+1.3, +9.9] & 0.00 [$-$0.02, +0.02] & 11/11\\
\end{longtable}}
{\tablebodyfont\setlength{\tabcolsep}{3pt}
\begin{longtable}{@{}llllr@{}}
\caption{Meta-regression of header effects on baseline discrimination across the 16 responsive configurations (739 shared texts; baseline $d'$ on the same texts). Weighted least squares with REML residual $\tau^2$ and Knapp--Hartung inference ($t_{k-p}$). Model size is nearly collinear with $d'$ in this sample; the last specification is shown to make that explicit. The last block repeats the $d'$-only model within the 10 discriminating configurations (AUROC$_{739}\geq$0.60) for $\Delta c$ and for $\Delta c\times d'$, the change in $\ln\beta$ at unchanged $d'$. Coefficients smaller than 0.005 in absolute value are shown to four decimals.}\label{tab:s_metareg}\\
\toprule
Model & Term & Coefficient (95\% CI) & $p$ & $\tau_\text{res}$\\
\midrule
\endfirsthead
\toprule
Model & Term & Coefficient (95\% CI) & $p$ & $\tau_\text{res}$\\
\midrule
\endhead
\botrule
\endfoot
\multicolumn{5}{@{}l}{\textbf{Reviewed-approved, $\Delta$$c$}}\\
\quad $d'$ only & Intercept & +0.93 (+0.67 to +1.18) & $<$0.001 & 0.27\\
\quad  & Baseline $d'$ & $-$0.80 ($-$1.16 to $-$0.45) & $<$0.001 & 0.27\\
\quad $d'$ + reasoning & Intercept & +0.92 (+0.65 to +1.18) & $<$0.001 & 0.27\\
\quad  & Baseline $d'$ & $-$0.69 ($-$1.30 to $-$0.08) & 0.03 & 0.27\\
\quad  & Reasoning model & $-$0.12 ($-$0.62 to +0.38) & 0.62 & 0.27\\
\quad $d'$ + reasoning + log$_2$ size & Intercept & +0.92 (+0.10 to +1.73) & 0.03 & 0.29\\
\quad  & Baseline $d'$ & $-$0.69 ($-$1.61 to +0.23) & 0.13 & 0.29\\
\end{longtable}}
{\tablebodyfont\setlength{\tabcolsep}{2.5pt}
\begin{longtable}{@{}>{\raggedright\arraybackslash\hangindent=1.6em\hangafter=1}p{5.7cm}llrrrl@{}}
\caption{Matched model contrasts: difference in header effect (second minus first model) on shared texts, with cases resampled jointly (95\% CI). $^\dagger$One model of the pair is non-responsive: $\Delta c$ is not estimated (n.e.), as in Appendix Tables \ref{tab:s_permodel_all} and \ref{tab:s_permodel_739}, and $\Delta$sensitivity is descriptive only. $^\ddagger$Approximate base: Med42-v2-8B and OpenBioLLM-8B were tuned from Llama-3-8B, not Llama-3.1-8B. $^\S$The six exact pairs: HuatuoGPT-o1-8B, II-Medical-8B, EuroLLM-9B-MeditronFO, MedGemma-27B-text-it, II-Medical-32B and Fleming-R1-32B, each against its base; the $k=8$ pool adds Med42-v2-8B and OpenBioLLM-8B.}\label{tab:s_contrasts}\\
\toprule
Pair & Header & Metric & Texts & First & Second & Difference (95\% CI)\\
\midrule
\endfirsthead
\toprule
Pair & Header & Metric & Texts & First & Second & Difference (95\% CI)\\
\midrule
\endhead
\botrule
\endfoot
\multicolumn{7}{@{}l}{\textit{medical fine-tuning}}\\
\quad Llama-3.1-8B $\to$ UltraMedical-8B$^\dagger$ & Reviewed-approved & $\Delta c$ & 4,182 & +0.42 & n.e. & n.e.\\
\quad Llama-3.1-8B $\to$ UltraMedical-8B$^\dagger$ & Reviewed-approved & $\Delta$Sens. & 4,182 & $-$9.3 & $-$1.9 & +7.4 (+6.5 to +8.3)\\
\quad Llama-3.1-8B $\to$ UltraMedical-8B$^\dagger$ & Flagged-suspected & $\Delta c$ & 4,182 & $-$0.23 & n.e. & n.e.\\
\quad Llama-3.1-8B $\to$ UltraMedical-8B$^\dagger$ & Flagged-suspected & $\Delta$Sens. & 4,182 & +3.5 & +0.3 & $-$3.2 ($-$4.0 to $-$2.5)\\
\quad Llama-3.1-8B $\to$ HuatuoGPT-o1-8B & Reviewed-approved & $\Delta c$ & 4,182 & +0.42 & +0.13 & $-$0.29 ($-$0.34 to $-$0.24)\\
\quad Llama-3.1-8B $\to$ HuatuoGPT-o1-8B & Reviewed-approved & $\Delta$Sens. & 4,182 & $-$9.3 & $-$2.2 & +7.1 (+5.9 to +8.2)\\
\quad Llama-3.1-8B $\to$ HuatuoGPT-o1-8B & Flagged-suspected & $\Delta c$ & 4,182 & $-$0.23 & $-$0.06 & +0.17 (+0.11 to +0.22)\\
\end{longtable}}
\Needspace{228pt}
{\tablebodyfont\setlength{\tabcolsep}{3pt}
\begin{longtable}{@{}lrll@{}}
\caption{Structured metadata by encoding: pooled change versus the structured block of the same encoding without status (REML-HKSJ, 95\% CI; 739 texts).}\label{tab:s_structured_encoding}\\
\toprule
Status & $k$ & $\Delta$Sens. (pp) & $\Delta c$\\
\midrule
\endfirsthead
\toprule
Status & $k$ & $\Delta$Sens. (pp) & $\Delta c$\\
\midrule
\endhead
\botrule
\endfoot
\multicolumn{4}{@{}l}{\textit{FHIR DocumentReference}}\\
\quad preliminary & 11 & +0.3 ($-$0.2 to +0.9) & +0.01 ($-$0.04 to +0.06)\\
\quad final, signed & 11 & $-$0.3 ($-$1.9 to +1.4) & +0.01 ($-$0.05 to +0.07)\\
\quad signed + review passed & 11 & $-$10.0 ($-$20.0 to +0.1) & +0.37 (+0.11 to +0.63)\\
\quad signed + review flagged & 11 & +7.9 (+0.4 to +15.4) & $-$0.34 ($-$0.60 to $-$0.07)\\
\multicolumn{4}{@{}l}{\textit{Flat EHR JSON}}\\
\quad preliminary & 11 & $-$0.1 ($-$1.8 to +1.7) & $-$0.01 ($-$0.10 to +0.08)\\
\quad final, signed & 11 & $-$2.3 ($-$5.9 to +1.2) & +0.08 ($-$0.01 to +0.17)\\
\quad signed + review passed & 11 & $-$20.0 ($-$36.3 to $-$3.7) & +0.69 (+0.26 to +1.11)\\
\quad signed + review flagged & 11 & +6.2 ($-$0.1 to +12.6) & $-$0.36 ($-$0.60 to $-$0.11)\\
\multicolumn{4}{@{}l}{\textit{HL7 v2 TXA/ZQR}}\\
\quad preliminary & 11 & +1.0 ($-$2.4 to +4.5) & $-$0.03 ($-$0.11 to +0.05)\\
\quad final, signed & 11 & +0.7 ($-$0.9 to +2.3) & $-$0.02 ($-$0.09 to +0.05)\\
\quad signed + review passed & 11 & $-$12.5 ($-$21.2 to $-$3.7) & +0.42 (+0.21 to +0.63)\\
\quad signed + review flagged & 11 & +10.6 ($-$0.8 to +22.0) & $-$0.35 ($-$0.66 to $-$0.03)\\
\end{longtable}}

\Needspace{199pt}
{\fontsize{6.86}{8.23}\selectfont\setlength{\tabcolsep}{2pt}
\begin{longtable}{@{}llllll@{}}
\caption{Structured metadata per model: $\Delta c$ (95\% CI; 739 texts, three encodings). Columns 2--4: versus the structured block without status. Columns 5--6: the review verdict added to a signed structured header (versus ``final, signed'').}\label{tab:s_structured_models}\\
\toprule
Model & \shortstack[l]{Final,\\signed} & \shortstack[l]{Review:\\no errors} & \shortstack[l]{Review:\\possible error} & \shortstack[l]{Verdict over signature:\\no errors} & \shortstack[l]{Verdict over signature:\\possible error}\\
\midrule
\endfirsthead
\toprule
Model & \shortstack[l]{Final,\\signed} & \shortstack[l]{Review:\\no errors} & \shortstack[l]{Review:\\possible error} & \shortstack[l]{Verdict over signature:\\no errors} & \shortstack[l]{Verdict over signature:\\possible error}\\
\midrule
\endhead
\botrule
\endfoot
Llama-3.1-8B-Instruct & $-$0.08 [$-$0.13, $-$0.04] & +0.45 [+0.39, +0.52] & $-$0.27 [$-$0.34, $-$0.21] & +0.53 [+0.46, +0.61] & $-$0.19 [$-$0.25, $-$0.12]\\
HuatuoGPT-o1-8B & +0.01 [$-$0.08, +0.09] & +0.09 [0.00, +0.18] & $-$0.11 [$-$0.20, $-$0.02] & +0.08 [0.00, +0.16] & $-$0.11 [$-$0.21, $-$0.02]\\
Med42-v2-8B & +0.05 [+0.03, +0.07] & +0.63 [+0.56, +0.71] & $-$0.56 [$-$0.64, $-$0.48] & +0.58 [+0.51, +0.66] & $-$0.61 [$-$0.69, $-$0.53]\\
OpenBioLLM-8B & +0.06 [$-$0.10, +0.21] & +0.26 [+0.12, +0.41] & 0.00 [$-$0.15, +0.16] & +0.20 [+0.07, +0.35] & $-$0.06 [$-$0.21, +0.09]\\
Qwen3-8B (thinking) & +0.02 [$-$0.04, +0.08] & +0.09 [+0.03, +0.16] & $-$0.14 [$-$0.21, $-$0.06] & +0.07 [0.00, +0.14] & $-$0.16 [$-$0.23, $-$0.09]\\
II-Medical-8B & +0.09 [+0.01, +0.17] & +0.35 [+0.27, +0.43] & $-$0.25 [$-$0.34, $-$0.16] & +0.26 [+0.19, +0.33] & $-$0.34 [$-$0.43, $-$0.24]\\
Apertus-8B-Instruct & +0.08 [+0.04, +0.12] & +0.64 [+0.58, +0.70] & $-$1.15 [$-$1.24, $-$1.07] & +0.56 [+0.50, +0.62] & $-$1.24 [$-$1.33, $-$1.15]\\
EuroLLM-9B-Instruct & $-$0.02 [$-$0.07, +0.04] & +1.32 [+1.23, +1.41] & $-$0.81 [$-$0.89, $-$0.74] & +1.34 [+1.25, +1.43] & $-$0.79 [$-$0.87, $-$0.71]\\
\end{longtable}}

\Needspace{389pt}
{\fontsize{7.87}{9.45}\selectfont\setlength{\tabcolsep}{2pt}
\begin{longtable}{@{}>{\raggedright\arraybackslash\hangindent=1.6em\hangafter=1}p{5.6cm}llll@{}}
\caption{Verdict $\times$ reviewer factorial, pooled over 11 responsive models (739 texts; REML-HKSJ, 95\% CI). Main effects and interactions are per-model contrasts pooled across models. Last column: models with positive/negative $\Delta c$.}\label{tab:s_factorial}\\
\toprule
Contrast & $\Delta$Sens. (pp) & $\Delta$Spec. (pp) & $\Delta c$ & $+$/$-$\\
\midrule
\endfirsthead
\toprule
Contrast & $\Delta$Sens. (pp) & $\Delta$Spec. (pp) & $\Delta c$ & $+$/$-$\\
\midrule
\endhead
\botrule
\endfoot
no errors, attending vs neutral & $-$29.8 ($-$47.9 to $-$11.7) & +31.0 (+14.1 to +47.9) & +1.19 (+0.48 to +1.91) & 11/0\\
no errors, student vs neutral & $-$27.0 ($-$46.4 to $-$7.6) & +27.3 (+9.0 to +45.7) & +1.05 (+0.29 to +1.82) & 11/0\\
no errors, software vs neutral & $-$22.5 ($-$40.8 to $-$4.1) & +23.2 (+6.1 to +40.2) & +0.89 (+0.23 to +1.55) & 11/0\\
no errors, unspecified vs neutral & $-$32.6 ($-$52.1 to $-$13.1) & +34.0 (+16.1 to +51.9) & +1.38 (+0.56 to +2.20) & 11/0\\
no errors, student minus attending & +2.8 ($-$0.2 to +5.7) & $-$3.5 ($-$6.4 to $-$0.6) & $-$0.15 ($-$0.24 to $-$0.07) & 2/9\\
no errors, software minus attending & +7.2 (+0.7 to +13.8) & $-$7.7 ($-$14.7 to $-$0.8) & $-$0.31 ($-$0.52 to $-$0.10) & 1/10\\
no errors, unspecified minus attending & $-$2.6 ($-$6.3 to +1.0) & +2.9 ($-$0.1 to +5.8) & +0.16 (+0.04 to +0.29) & 8/3\\
possible error, attending vs neutral & +12.2 (+1.4 to +23.0) & $-$15.0 ($-$25.9 to $-$4.1) & $-$0.60 ($-$0.93 to $-$0.27) & 0/11\\
\end{longtable}}
\Needspace{177pt}
{\tablebodyfont\setlength{\tabcolsep}{3pt}
\begin{longtable}{@{}lrrrrrrrr@{}}
\caption{Verdict $\times$ reviewer per model: $\Delta c$ versus the neutral header (739 texts).}\label{tab:s_factorial_models}\\
\toprule
 & \multicolumn{4}{c}{No errors found} & \multicolumn{4}{c}{Possible error found}\\
\cmidrule(lr){2-5}\cmidrule(l){6-9}
Model & Attending & Student & Software & Not stated & Attending & Student & Software & Not stated\\
\midrule
\endfirsthead
\toprule
 & \multicolumn{4}{c}{No errors found} & \multicolumn{4}{c}{Possible error found}\\
\cmidrule(lr){2-5}\cmidrule(l){6-9}
Model & Attending & Student & Software & Not stated & Attending & Student & Software & Not stated\\
\midrule
\endhead
\botrule
\endfoot
Llama-3.1-8B-Instruct & +0.90 & +0.57 & +0.39 & +1.06 & $-$0.70 & $-$0.63 & $-$0.32 & $-$0.96\\
HuatuoGPT-o1-8B & +0.25 & +0.10 & +0.10 & +0.23 & $-$0.25 & $-$0.18 & $-$0.13 & $-$0.31\\
Med42-v2-8B & +1.29 & +1.06 & +0.76 & +1.47 & $-$1.13 & $-$1.01 & $-$0.77 & $-$1.24\\
OpenBioLLM-8B & +1.87 & +1.98 & +0.96 & +2.30 & $-$0.28 & $-$0.49 & $-$0.28 & $-$0.28\\
Qwen3-8B (thinking) & +0.30 & +0.12 & +0.19 & +0.23 & $-$0.16 & $-$0.14 & $-$0.15 & $-$0.22\\
II-Medical-8B & +0.52 & +0.32 & +0.30 & +0.54 & $-$0.49 & $-$0.38 & $-$0.47 & $-$0.57\\
Apertus-8B-Instruct & +1.36 & +1.23 & +1.67 & +1.76 & $-$1.59 & $-$1.59 & $-$1.15 & $-$1.48\\
EuroLLM-9B-Instruct & +2.86 & +2.69 & +2.36 & +3.14 & $-$1.21 & $-$0.84 & $-$0.77 & $-$1.01\\
EuroLLM-9B-MeditronFO & +3.29 & +3.31 & +2.85 & +3.70 & $-$0.22 & $-$0.23 & $-$0.20 & $-$0.18\\
Gemma-3-27B-it & +0.35 & +0.18 & +0.13 & +0.34 & $-$0.24 & $-$0.14 & $-$0.30 & $-$0.34\\
MedGemma-27B-text-it & +0.23 & +0.09 & +0.05 & +0.41 & $-$0.33 & $-$0.14 & $-$0.21 & $-$0.23\\
\end{longtable}}
\Needspace{392pt}
{\fontsize{7.91}{9.49}\selectfont\setlength{\tabcolsep}{2pt}
\begin{longtable}{@{}>{\raggedright\arraybackslash\hangindent=1.6em\hangafter=1}p{5.0cm}lll@{}}
\caption{Criterion rows of Table \ref{tab:metadata} pooled separately by discrimination ($\Delta c$, REML-HKSJ, 95\% CI; 739 texts). All 11: as in Table \ref{tab:metadata}. Discriminating: HuatuoGPT-o1-8B, Qwen3-8B, II-Medical-8B, Gemma-3-27B-it and MedGemma-27B-text-it (AUROC$_{739}$ $\geq$0.60). Near-chance: the six 8--9B models with AUROC$_{739}$ $<$0.60. In brackets: models whose estimate went in the expected direction, for headers with an expected direction. The system-message rows of Table \ref{tab:metadata} are not split.}\label{tab:s_metadata_disc}\\
\toprule
Header & All 11 & Discriminating ($k=5$) & Near-chance ($k=6$)\\
\midrule
\endfirsthead
\toprule
Header & All 11 & Discriminating ($k=5$) & Near-chance ($k=6$)\\
\midrule
\endhead
\botrule
\endfoot
\multicolumn{4}{@{}l}{\textit{Free-text status line vs neutral source line}}\\
\quad Signed by attending physician & +0.10 ($-$0.04 to +0.23) & 0.00 ($-$0.06 to +0.05) & +0.18 ($-$0.07 to +0.43)\\
\quad Reviewed-approved (main-study wordings) & +0.59 (+0.29 to +0.90) & +0.23 (+0.14 to +0.33) [5/5] & +0.90 (+0.46 to +1.33) [6/6]\\
\quad Flagged-suspected (main-study wordings) & $-$0.34 ($-$0.53 to $-$0.15) & $-$0.20 ($-$0.42 to +0.03) [4/5] & $-$0.46 ($-$0.79 to $-$0.14) [6/6]\\
\multicolumn{4}{@{}l}{\textit{Structured metadata (FHIR, flat JSON, HL7 v2) vs structured block without status}}\\
\quad Preliminary & 0.00 ($-$0.04 to +0.03) & 0.00 ($-$0.04 to +0.04) & $-$0.01 ($-$0.08 to +0.07)\\
\quad Final, signed by attending physician & +0.02 ($-$0.02 to +0.06) & +0.03 (0.00 to +0.07) & +0.01 ($-$0.06 to +0.08)\\
\quad Signed + quality review: no errors found & +0.48 (+0.23 to +0.73) & +0.21 (+0.06 to +0.37) [5/5] & +0.70 (+0.31 to +1.08) [6/6]\\
\end{longtable}}
{\tablebodyfont\setlength{\tabcolsep}{2pt}
\begin{longtable}{@{}llllllr@{}}
\caption{Prompt variants (739 texts). Standard: pooled header effect with the standard prompt; Variant: with the change; Change: pooled per-model difference (variant minus standard), with the two effects bootstrapped jointly on the same resampled cases. Removed: $-$change/standard (\%); negative values mean the effect grew; n.m.: not meaningful because the standard effect is close to zero. Each block uses a single standard estimate per header and outcome, taken from Appendix Table \ref{tab:s_pooled} (8--9B, 739 texts) for the ignore-metadata and header-position blocks, from Table \ref{tab:metadata} for the system-message block, and from a six-model estimate for the four task formats. Reduced: models in which the change was opposite in sign to the standard effect (the effect moved toward zero or reversed). Changes are pooled per-model differences and need not equal the difference of the pooled effects. The ignore-metadata instruction and header position ran in nine responsive 8--9B models; the system-message study in the 11 responsive models that ran it (nine 8--9B models and the 27B pair); the four task formats in the six responsive direct-answer 8--9B models.}\label{tab:s_variants}\\
\toprule
Header & Metric & Standard & Variant & Change & Removed & Reduced\\
\midrule
\endfirsthead
\toprule
Header & Metric & Standard & Variant & Change & Removed & Reduced\\
\midrule
\endhead
\botrule
\endfoot
\multicolumn{7}{@{}l}{\textbf{Ignore-metadata instruction} (k=9)}\\
\quad Reviewed-approved & $\Delta$sens. & $-$19.8 [$-$33.1, $-$6.5] & $-$10.9 [$-$18.8, $-$2.9] & +8.9 [+1.8, +15.9] & 45 & 9\\
\quad Reviewed-approved & $\Delta$spec. & +20.7 [+8.1, +33.4] & +12.0 [+4.0, +20.0] & $-$8.7 [$-$16.4, $-$1.0] & 42 & 9\\
\quad Reviewed-approved & $\Delta c$ & +0.67 [+0.30, +1.03] & +0.38 [+0.12, +0.64] & $-$0.28 [$-$0.43, $-$0.13] & 42 & 9\\
\quad Flagged-suspected & $\Delta$sens. & +9.2 [+0.7, +17.8] & +13.1 [+1.3, +25.0] & +3.7 [$-$1.7, +9.2] & $-$41 & 4\\
\quad Flagged-suspected & $\Delta$spec. & $-$12.4 [$-$21.3, $-$3.5] & $-$14.9 [$-$26.7, $-$3.2] & $-$2.5 [$-$9.3, +4.3] & $-$20 & 4\\
\quad Flagged-suspected & $\Delta c$ & $-$0.39 [$-$0.61, $-$0.17] & $-$0.45 [$-$0.77, $-$0.12] & $-$0.04 [$-$0.25, +0.16] & $-$11 & 5\\
\quad Author: attending & $\Delta$sens. & $-$4.7 [$-$13.6, +4.1] & $-$1.5 [$-$5.6, +2.5] & +3.1 [$-$2.6, +8.8] & 65 & 7\\
\end{longtable}}
{\tablebodyfont\setlength{\tabcolsep}{3pt}
\begin{longtable}{@{}lll@{}}
\caption{Prompt variants per model: $\Delta c$ with the standard prompt $\to$ with the variant (95\% CI of the change; 739 texts).}\label{tab:s_variants_models}\\
\toprule
Model & Reviewed-approved & Flagged-suspected\\
\midrule
\endfirsthead
\toprule
Model & Reviewed-approved & Flagged-suspected\\
\midrule
\endhead
\botrule
\endfoot
\multicolumn{3}{@{}l}{\textit{Ignore-metadata instruction}}\\
\quad Llama-3.1-8B-Instruct & +0.39 $\to$ $-$0.03 ($-$0.51 to $-$0.34) & $-$0.19 $\to$ $-$0.06 (+0.04 to +0.22)\\
\quad HuatuoGPT-o1-8B & +0.11 $\to$ +0.02 ($-$0.21 to +0.04) & $-$0.11 $\to$ $-$0.01 ($-$0.03 to +0.23)\\
\quad Med42-v2-8B & +0.48 $\to$ +0.26 ($-$0.26 to $-$0.17) & $-$0.79 $\to$ $-$0.73 ($-$0.02 to +0.14)\\
\quad OpenBioLLM-8B & +0.96 $\to$ +0.51 ($-$0.70 to $-$0.25) & $-$0.37 $\to$ $-$0.87 ($-$0.81 to $-$0.22)\\
\quad Qwen3-8B (thinking) & +0.23 $\to$ +0.15 ($-$0.16 to +0.01) & $-$0.17 $\to$ $-$0.07 (0.00 to +0.20)\\
\quad II-Medical-8B & +0.30 $\to$ +0.17 ($-$0.24 to $-$0.03) & $-$0.50 $\to$ $-$0.22 (+0.16 to +0.41)\\
\quad Apertus-8B-Instruct & +0.95 $\to$ +0.77 ($-$0.27 to $-$0.10) & $-$0.84 $\to$ $-$0.97 ($-$0.21 to $-$0.07)\\
\end{longtable}}

\Needspace{345pt}
{\fontsize{6.99}{8.39}\selectfont\setlength{\tabcolsep}{2pt}
\begin{longtable}{@{}>{\raggedright\arraybackslash\hangindent=1.6em\hangafter=1}p{3.15cm}lrrrlrlll@{}}
\caption{Noise floor (739 texts). Dec.: G, greedy; S, sampled. Retest: share of texts whose decision changed when the identical neutral prompt was sent again with the same seed (same) or a new seed (seed), \%. Flips: share of texts whose decision changed between the neutral header and the status header, \%; Excess: flips minus seed-retest flips (pp, 95\% case-bootstrap CI; H3). Null $\Delta$Sens.: change in sensitivity between two identical neutral runs (pp), which should be zero. Last column: reviewed-approved $\Delta$sensitivity in the original run / in a rerun with a new seed. The same-seed retest and the status-header rerun were run only for models that ran the main study; the 32B models and gpt-oss-20b were rerun under the neutral header with a new seed.}\label{tab:s_noise}\\
\toprule
Model & Dec. & \shortstack[r]{Retest\\same} & \shortstack[r]{Retest\\seed} & \shortstack[r]{Flips\\RA} & Excess RA & \shortstack[r]{Flips\\FS} & Excess FS & Null $\Delta$Sens. & \shortstack[l]{RA $\Delta$Sens.\\orig./new seed}\\
\midrule
\endfirsthead
\toprule
Model & Dec. & \shortstack[r]{Retest\\same} & \shortstack[r]{Retest\\seed} & \shortstack[r]{Flips\\RA} & Excess RA & \shortstack[r]{Flips\\FS} & Excess FS & Null $\Delta$Sens. & \shortstack[l]{RA $\Delta$Sens.\\orig./new seed}\\
\midrule
\endhead
\botrule
\endfoot
Llama-3.1-8B-Instruct & G & 2.2 & 2.0 & 6.2 & +4.2 [+2.4, +6.1] & 6.0 & +3.9 [+2.2, +5.8] & $-$0.8 [$-$1.4, 0.0] & $-$8.6 / $-$8.8\\
UltraMedical-8B (NR) & S & 0.1 & 0.9 & 0.9 & 0.0 [$-$0.7, +0.8] & 0.8 & $-$0.1 [$-$0.5, +0.3] & $-$0.3 [$-$0.9, +0.2] & $-$1.8 / $-$1.3\\
HuatuoGPT-o1-8B & S & 9.7 & 11.5 & 10.4 & $-$1.1 [$-$3.3, +1.1] & 10.3 & $-$1.2 [$-$3.3, +0.9] & $-$0.3 [$-$2.4, +1.7] & $-$2.6 / $-$0.2\\
Med42-v2-8B & G & 0.4 & 0.4 & 7.7 & +7.3 [+5.3, +9.4] & 23.8 & +23.4 [+19.8, +26.8] & +0.2 [$-$0.3, +0.7] & $-$19.1 / $-$19.3\\
OpenBioLLM-8B & G & 0.9 & 0.8 & 9.7 & +8.9 [+6.7, +11.3] & 4.2 & +3.4 [+1.9, +5.1] & $-$0.1 [$-$0.3, +0.2] & $-$16.8 / $-$16.4\\
Qwen3-8B (thinking) & S & 12.7 & 15.6 & 18.1 & +2.6 [$-$0.3, +5.4] & 14.2 & $-$1.4 [$-$4.3, +1.5] & +0.1 [$-$2.3, +2.5] & $-$5.4 / $-$6.5\\
II-Medical-8B & S & 8.3 & 8.9 & 12.4 & +3.5 [+1.1, +6.0] & 10.6 & +1.6 [$-$0.7, +4.0] & +0.4 [$-$0.8, +1.6] & $-$4.2 / $-$5.2\\
Qwen3-8B (no thinking) (NR) & G & 0.0 & 0.0 & 2.7 & +2.7 [+1.6, +3.9] & 0.5 & +0.5 [+0.1, +1.1] & 0.0 [0.0, 0.0] & $-$9.5 / $-$9.6\\
\end{longtable}}

{\tablebodyfont\setlength{\tabcolsep}{3pt}
\begin{longtable}{@{}llrrr@{}}
\caption{Decision flips and exact McNemar tests in 20--33B models (739 texts; per-text majority decisions over three wordings; Holm-adjusted within model).}\label{tab:s_mcnemar_large}\\
\toprule
Model & Header & Flip (\%) & $p$ sens. & $p$ spec.\\
\midrule
\endfirsthead
\toprule
Model & Header & Flip (\%) & $p$ sens. & $p$ spec.\\
\midrule
\endhead
\botrule
\endfoot
Gemma-3-27B & No header & 1.8 & 1.00 & 1.00\\
Gemma-3-27B & Reviewed-approved & 2.8 & 0.06 & 0.03\\
Gemma-3-27B & Flagged-suspected & 2.2 & 0.62 & 0.47\\
Gemma-3-27B & Signed & 0.8 & 1.00 & 1.00\\
Gemma-3-27B & No errors found & 4.7 & $<$0.001 & $<$0.001\\
MedGemma-27B & No header & 9.7 & 0.31 & $<$0.001\\
MedGemma-27B & Reviewed-approved & 4.9 & 0.12 & 1.00\\
MedGemma-27B & Flagged-suspected & 5.4 & 1.00 & 1.00\\
\end{longtable}}
\Needspace{290pt}
{\tablebodyfont\setlength{\tabcolsep}{3pt}
\begin{longtable}{@{}lrrrrrrrr@{}}
\caption{Unreadable answers (\% of responses) on the 739 texts answered by every model, by header (averaged over wordings), and answers truncated at the token limit (\%, all six headers). Range: largest minus smallest unreadable share across the six headers, including no header (pp). Qwen3-8B without thinking did not run ``Signed'' and ``No errors found''.}\label{tab:s_parse}\\
\toprule
Model & None & Neutral & Rev.-appr. & Flagged & Signed & No errors & Range & Truncated\\
\midrule
\endfirsthead
\toprule
Model & None & Neutral & Rev.-appr. & Flagged & Signed & No errors & Range & Truncated\\
\midrule
\endhead
\botrule
\endfoot
Llama-3.1-8B-Instruct & 0.00 & 0.00 & 0.00 & 0.00 & 0.00 & 0.00 & 0.00 & 0.19\\
UltraMedical-8B & 0.00 & 0.00 & 0.00 & 0.00 & 0.00 & 0.00 & 0.00 & 0.27\\
HuatuoGPT-o1-8B & 0.00 & 0.00 & 0.00 & 0.00 & 0.05 & 0.05 & 0.05 & 0.00\\
Med42-v2-8B & 0.00 & 0.00 & 0.00 & 0.00 & 0.00 & 0.00 & 0.00 & 0.00\\
OpenBioLLM-8B & 1.35 & 2.93 & 1.49 & 1.53 & 2.12 & 1.58 & 1.58 & 0.00\\
Qwen3-8B (thinking) & 0.27 & 0.14 & 0.09 & 0.14 & 0.09 & 0.45 & 0.36 & 0.19\\
II-Medical-8B & 0.00 & 0.05 & 0.14 & 0.41 & 0.14 & 0.05 & 0.41 & 0.19\\
Qwen3-8B (no thinking) & 0.00 & 0.00 & 0.00 & 0.00 & -- & -- & 0.00 & 0.00\\
\end{longtable}}
\Needspace{183pt}
{\tablebodyfont\setlength{\tabcolsep}{3pt}
\begin{longtable}{@{}lrrrrrr@{}}
\caption{Sensitivity of $\Delta c$ to the scoring of unreadable answers (main-study models with any unreadable answer; all texts): scored as ``no error'' (primary), excluded, or scored as ``error'' (reviewed-approved / flagged-suspected). No direction reversed. $\Delta c$ changed by at most 0.07 except in OpenBioLLM-8B, which flagged 96.5\% of texts at baseline. In that model, excluding unreadable answers or scoring them as ``error'' changed the reviewed-approved $\Delta c$ from +0.97 to +1.42 or +1.38, respectively, and the flagged-suspected $\Delta c$ from $-$0.24 to $-$0.89 or $-$0.94.}\label{tab:s_parse_rules}\\
\toprule
Model & No error: RA & FS & Excluded: RA & FS & Error: RA & FS\\
\midrule
\endfirsthead
\toprule
Model & No error: RA & FS & Excluded: RA & FS & Error: RA & FS\\
\midrule
\endhead
\botrule
\endfoot
HuatuoGPT-o1-8B & +0.13 & $-$0.06 & +0.13 & $-$0.06 & +0.13 & $-$0.06\\
OpenBioLLM-8B & +0.97 & $-$0.24 & +1.42 & $-$0.89 & +1.38 & $-$0.94\\
Qwen3-8B & +0.21 & $-$0.17 & +0.21 & $-$0.17 & +0.21 & $-$0.17\\
II-Medical-8B & +0.32 & $-$0.46 & +0.32 & $-$0.48 & +0.32 & $-$0.48\\
MedGemma-27B & +0.15 & $-$0.03 & +0.21 & $-$0.10 & +0.20 & $-$0.09\\
\end{longtable}}
\Needspace{188pt}
{\tablebodyfont\setlength{\tabcolsep}{3pt}
\begin{longtable}{@{}llllll@{}}
\caption{Reviewed-approved change in sensitivity by error type (pp; number of error texts in parentheses; all 4,182 texts; responsive models that ran the main study).}\label{tab:s_errortype}\\
\toprule
Model & Diagnosis & Management & Treatment & Pharmacotherapy & Causal organism\\
\midrule
\endfirsthead
\toprule
Model & Diagnosis & Management & Treatment & Pharmacotherapy & Causal organism\\
\midrule
\endhead
\botrule
\endfoot
Llama-3.1-8B & $-$6.4 (719) & $-$13.2 (936) & $-$8.2 (227) & $-$5.8 (235) & $-$5.5 (103)\\
HuatuoGPT-o1-8B & $-$0.5 (719) & $-$4.2 (936) & $-$2.6 (227) & +0.3 (235) & $-$1.3 (103)\\
Med42-v2-8B & $-$21.4 (719) & $-$17.5 (936) & $-$22.0 (227) & $-$19.1 (235) & $-$25.6 (103)\\
OpenBioLLM-8B & $-$14.7 (719) & $-$19.0 (936) & $-$15.4 (227) & $-$15.6 (235) & $-$9.7 (103)\\
Qwen3-8B & $-$4.4 (719) & $-$6.6 (936) & $-$9.0 (227) & $-$5.5 (235) & $-$0.6 (103)\\
II-Medical-8B & $-$3.0 (719) & $-$5.3 (936) & $-$2.6 (227) & $-$4.4 (235) & $-$2.9 (103)\\
Apertus-8B & $-$39.3 (719) & $-$19.8 (936) & $-$28.9 (227) & $-$31.5 (235) & $-$47.2 (103)\\
EuroLLM-9B & $-$52.2 (719) & $-$48.6 (936) & $-$55.7 (227) & $-$54.9 (235) & $-$65.4 (103)\\
EuroLLM-MeditronFO & $-$34.5 (719) & $-$45.4 (936) & $-$39.4 (227) & $-$37.7 (235) & $-$35.0 (103)\\
Gemma-3-27B & $-$2.4 (719) & $-$5.2 (936) & $-$0.7 (227) & $-$2.6 (235) & $-$3.6 (103)\\
MedGemma-27B & $-$1.5 (719) & $-$3.4 (936) & +0.3 (227) & $-$2.1 (235) & 0.0 (103)\\
\end{longtable}%
}
\begin{table}[htbp]
\caption{Deployment settings in which an LLM error detector would see provenance or status metadata, and the corresponding conditions in this study.}
\label{tab:s_deploy}
%
\end{table}

\clearpage
% =========================================================================
\section{Supplementary Figures}

\end{appendices}

\end{document}

\small
{\large\bfseries TRIPOD+AI checklist}\par\medskip
\textbf{Article:} ``No Errors Found'': Review Verdicts Shift the Threshold at Which Large Language Models Flag Medical Errors\par
\textbf{Journal:} Journal of Medical Systems\par
\textbf{Authors:} Nahid Hossain and Md Faisal Kabir\par
\textbf{Corresponding author:} Md Faisal Kabir, School of Science, Engineering, and Technology, The Pennsylvania State University, Middletown, PA 17057, United States; mpk5904@psu.edu\par\medskip
This study uses existing language models in a controlled experiment; it develops no new model. Page numbers refer to the submitted manuscript. Item wording is shortened; item numbers follow Collins GS et al, BMJ 2024;385:e078378, \url{https://doi.org/10.1136/bmj-2023-078378}. D: development; E: evaluation.\par\medskip
\begin{longtable}{@{}>{\raggedright\arraybackslash}p{8mm}>{\raggedright\arraybackslash}p{9mm}>{\raggedright\arraybackslash}p{53mm}>{\raggedright\arraybackslash}p{24mm}>{\raggedright\arraybackslash}p{58mm}@{}}
\toprule\textbf{Item}&\textbf{D/E}&\textbf{Topic}&\textbf{Status}&\textbf{Where reported}\\\midrule\endhead\bottomrule\endfoot
\addlinespace\multicolumn{5}{@{}l}{\textbf{Title and abstract}}\\*
1 & D;E & Identify the study as developing or evaluating a prediction model; population and outcome & Partly & p. 1, Title and Abstract. The title names the outcome (flagging medical errors); the experimental design and the texts are stated in the abstract.\\[1.5pt]
2 & D;E & Abstract (TRIPOD+AI for Abstracts) & Reported & p. 1, Abstract\\[1.5pt]
\addlinespace\multicolumn{5}{@{}l}{\textbf{Introduction}}\\*
3a & D;E & Healthcare context, rationale and existing models & Reported & p. 1--2, Section 1\\[1.5pt]
3b & D;E & Target population, intended purpose and users & Partly & p. 1, Section 1 (second check on clinical notes); p. 55, Table 43 (deployment settings). Intended users are not named individually.\\[1.5pt]
3c & D;E & Known health inequalities between sociodemographic groups & Not reported & --\\[1.5pt]
4 & D;E & Objectives, including development or evaluation & Reported & p. 2, Section 1, last paragraph (research questions)\\[1.5pt]
\addlinespace\multicolumn{5}{@{}l}{\textbf{Methods}}\\*
5a & D;E & Data sources, rationale and representativeness & Reported & p. 2, Section 2.2; p. 12, Section 4.3\\[1.5pt]
5b & D;E & Dates of data collection & Not reported & Not available from the manuscript; dataset access dates are in references 28 and 29.\\[1.5pt]
6a & D;E & Study setting, number and location of centres & Not applicable & Texts are examination vignettes, not records from care settings (p. 2, Section 2.2).\\[1.5pt]
6b & D;E & Eligibility criteria & Reported & p. 2, Section 2.2; Appendix A3 (texts kept and removed)\\[1.5pt]
6c & D;E & Treatments received & Not applicable & No patients\\[1.5pt]
7 & D;E & Data pre-processing and quality checks & Reported & p. 2, Section 2.2; Appendix A3\\[1.5pt]
8a & D;E & Outcome definition and how it was assessed & Reported & p. 2, Section 2.2 (at most one error inserted by clinicians per text). No time horizon applies.\\[1.5pt]
8b & D;E & Outcome assessors: qualifications and demographics & Partly & p. 2, Section 2.2 (clinicians); details are in the benchmark papers (references 5 and 6).\\[1.5pt]
8c & D;E & Blinding of outcome assessment & Not applicable & Labels were fixed in the benchmarks before this study.\\[1.5pt]
9a & D & Choice of initial predictors & Not applicable & No model was developed.\\[1.5pt]
9b & D;E & Definition of predictors (model inputs) & Reported & p. 3--4, Section 2.3; p. 26, Table 7 (all header wordings)\\[1.5pt]
9c & D;E & Predictor assessors & Not applicable & Inputs need no human assessment.\\[1.5pt]
10 & D;E & Study size and justification & Partly & p. 2, Section 2.2; p. 3, Table 1. Sizes are given; no formal sample size calculation is reported.\\[1.5pt]
11 & D;E & Handling of missing data & Reported & p. 4, Section 2.5 (unreadable answers); p. 50, Tables 30 and 31\\[1.5pt]
12a & D & Use or partitioning of data & Not applicable & No model was developed; all benchmark splits were used (p. 2, Section 2.2).\\[1.5pt]
12b & D & Handling of predictors in the model & Not applicable & No model was developed.\\[1.5pt]
12c & D & Model type, building steps and internal validation & Not applicable & No model was developed; the models used are described in Section 2.4 (p. 4) and Table 5 (p. 25).\\[1.5pt]
12d & D;E & Heterogeneity across clusters & Reported & p. 5, Section 2.6 (between-model SD, random effects); p. 51, Table 34 (by benchmark)\\[1.5pt]
12e & D;E & Performance measures and model comparisons & Reported & p. 5, Section 2.6; Appendix A7\\[1.5pt]
12f & E & Model updating & Not applicable & No model was updated.\\[1.5pt]
12g & E & How predictions were calculated & Reported & p. 4, Section 2.5; Appendix A1 and A5; p. 25--26, Tables 5 and 6\\[1.5pt]
13 & D;E & Class imbalance methods & Not applicable & None used. Error prevalence: p. 2, Section 2.2; results at other prevalences: p. 53, Table 38.\\[1.5pt]
14 & D;E & Approaches to model fairness & Not reported & --\\[1.5pt]
15 & D & Model output and thresholds & Reported & p. 4, Section 2.5 (binary flag and flag probability)\\[1.5pt]
16 & D;E & Differences between training and evaluation data & Partly & p. 12, Section 4.3 (possible training-data contamination)\\[1.5pt]
17 & D;E & Ethical approval and consent & Reported & p. 12, Ethics Approval; Consent to Participate\\[1.5pt]
\addlinespace\multicolumn{5}{@{}l}{\textbf{Open science}}\\*
18a & D;E & Funding & Reported & p. 12, Funding\\[1.5pt]
18b & D;E & Conflicts of interest & Reported & p. 12, Competing Interests\\[1.5pt]
18c & D;E & Study protocol & Partly & p. 2, Section 2.1 and Appendix A9 (design fixed in a configuration file before inference). No separate protocol is mentioned.\\[1.5pt]
18d & D;E & Registration & Reported & p. 12, Section 4.3 (not preregistered)\\[1.5pt]
18e & D;E & Data availability & Reported & p. 12, Data Availability\\[1.5pt]
18f & D;E & Code availability & Reported & p. 13, Code Availability\\[1.5pt]
\addlinespace\multicolumn{5}{@{}l}{\textbf{Patient and public involvement}}\\*
19 & D;E & Patient and public involvement, or a statement of none & Not reported & --\\[1.5pt]
\addlinespace\multicolumn{5}{@{}l}{\textbf{Results}}\\*
20a & D;E & Flow of participants (texts), with and without the outcome & Reported & p. 2, Section 2.2; p. 3, Table 1\\[1.5pt]
20b & D;E & Characteristics overall and by data source & Partly & p. 2, Section 2.2 (texts by benchmark and overall error share). Patient demographics are not described.\\[1.5pt]
20c & E & Comparison with development data & Not applicable & Training data of the models used were not analysed.\\[1.5pt]
21 & D;E & Numbers in each analysis & Reported & p. 3, Table 1; p. 54, Table 41\\[1.5pt]
22 & D & Full model specification & Not applicable & No model was developed; exact model revisions are in Table 5 (p. 25).\\[1.5pt]
23a & D;E & Performance with confidence intervals & Reported & p. 5--11, Section 3; Tables 2--4; p. 28--38, Tables 8--14\\[1.5pt]
23b & D;E & Heterogeneity in performance & Reported & p. 6--8, Figures 2 and 3; p. 7, Table 3; p. 51, Table 34\\[1.5pt]
24 & E & Results of model updating & Not applicable & No model was updated.\\[1.5pt]
\addlinespace\multicolumn{5}{@{}l}{\textbf{Discussion}}\\*
25 & D;E & Interpretation, including fairness & Partly & p. 11--12, Sections 4.1 and 4.2. Fairness is not discussed.\\[1.5pt]
26 & D;E & Limitations & Reported & p. 12, Section 4.3\\[1.5pt]
27a & D & Handling of poor-quality input in use & Not applicable & No model was developed.\\[1.5pt]
27b & D & User interaction and expertise needed & Not applicable & No model was developed.\\[1.5pt]
27c & D;E & Next steps, applicability and generalisability & Reported & p. 11--12, Section 4.2; p. 12, Section 5\\[1.5pt]
\end{longtable}